\documentclass[11pt]{article}
\ifdefined\pdfobjcompresslevel\pdfobjcompresslevel=0\relax\fi

\ifdefined\pdfinfoomitdate\pdfinfoomitdate=1\relax\fi
\ifdefined\pdfsuppressptexinfo\pdfsuppressptexinfo=15\relax\fi
\ifdefined\pdftrailerid\pdftrailerid{}\fi
\usepackage[preprint]{acl}
\usepackage{times}
\usepackage{latexsym}
\usepackage[T1]{fontenc}
\usepackage[utf8]{inputenc}
\usepackage{microtype}
\usepackage{inconsolata}
\usepackage{graphicx}

\usepackage{booktabs}
\usepackage{amsmath}
\usepackage{amssymb}
\usepackage{pifont}
\usepackage{tikz}
\usepackage{xspace}

\DeclareMathSizes{7.5}{7}{5}{5}
\DeclareMathSizes{8.5}{8}{6}{5}
\DeclareMathSizes{9.5}{9}{7}{5}

\newcommand{\mapbench}{\textup{\textbf{\textsc{BatchBench}}}\xspace}
\definecolor{bbInk}{HTML}{132543}
\definecolor{bbLink}{HTML}{22589B}
\definecolor{bbEdge}{HTML}{CBCFE9}
\definecolor{bbWash}{HTML}{F6F7FD}
\definecolor{bbViolet}{HTML}{6962CF}
\definecolor{bbAzure}{HTML}{387CE0}
\definecolor{bbTeal}{HTML}{28B5AC}
\AtBeginDocument{\hypersetup{citecolor=bbLink,linkcolor=bbLink,urlcolor=bbLink}}

\newcommand{\bbMark}{%
  \begin{tikzpicture}[x=1pt,y=1pt,baseline=2.5pt,line join=round]
    \fill[bbTeal,rounded corners=2.3pt] (0,6) rectangle (14.5,19);
    \filldraw[bbAzure,draw=white,line width=.85pt,rounded corners=2.3pt] (3.4,3) rectangle (18.1,16);
    \filldraw[bbViolet,draw=white,line width=.85pt,rounded corners=2.3pt] (6.8,0) rectangle (21.5,13);
    \draw[white,line cap=round,line width=.9pt] (9.3,10.2)--(12.7,10.2);
    \filldraw[bbInk,draw=white,line width=.85pt] (14.6,7.9)--(24.2,3.1)--(20,2.1)--(22.6,-2.1)--(20.2,-3.5)--(17.8,.6)--(15.1,-2.6)--cycle;
  \end{tikzpicture}}
\newcommand{\bbHeader}{%
  \hbox to\textwidth{\bbMark\kern4pt{\fontfamily{qhv}\bfseries\fontsize{16}{18}\selectfont\color{bbInk}BatchBench}\hfil}%
  \vskip4.5pt{\color{bbInk}\hrule height .65pt}}
\newsavebox{\bbAbstractBox}
\renewenvironment{abstract}{%
  \begin{lrbox}{\bbAbstractBox}\begin{minipage}{\dimexpr\textwidth-25pt\relax}
  {\centering \fontsize{14}{16}\selectfont\bfseries\color{bbInk}Abstract\par}
  \vspace{4pt}
  \fontsize{10.5}{12.1}\selectfont\setlength{\parindent}{0pt}\ignorespaces
}{%
  \par\end{minipage}\end{lrbox}%
  \noindent\begin{tikzpicture}
    \node[draw=bbEdge,fill=bbWash,rounded corners=9pt,line width=.7pt,inner xsep=12pt,inner ysep=8.5pt,outer sep=0pt]{\usebox{\bbAbstractBox}};
  \end{tikzpicture}\par}
\makeatletter
\newcommand{\bbTitleBlock}{%
  \vspace*{-49pt}\bbHeader
  \vspace{13pt}
  {\centering\color{bbInk}\bfseries\@title\par}
  \vspace{10pt}
  {\centering\noindent\begin{tabular}{@{}c@{\hspace{18pt}}c@{\hspace{18pt}}c@{\hspace{18pt}}c@{}}\@author\end{tabular}\par}
  \vspace{7pt}}
\makeatother

\title{{\fontsize{21}{23}\selectfont Act Fast, Stop Right:\par}
  {\fontsize{17.8}{20.5}\selectfont Benchmarking Adaptive Action Batching in GUI Agents\par}}

\author{
  Hang Yan\textsuperscript{1,\(\ast\)} & Chenxi Wang\textsuperscript{1,\(\ast\)} & Yumeng Fu\textsuperscript{1,\(\ast\)} & Xinyu Che\textsuperscript{1,\(\ast\)}\\[2pt]
  Ji Chen\textsuperscript{1} & Yifei Li\textsuperscript{1} & Zhangxuan Gu\textsuperscript{\(\dagger\)} & Jun Liu\textsuperscript{1,\(\dagger\)}\\[6pt]
  \multicolumn{4}{c}{\normalfont\large\bfseries\textsuperscript{1}Xi'an Jiaotong University}\\[2pt]
  \multicolumn{4}{c}{\normalfont\normalsize\hypersetup{urlcolor=bbInk}\href{mailto:hyan@stu.xjtu.edu.cn}{\texttt{hyan@stu.xjtu.edu.cn}}\hspace{18pt}\href{mailto:zhangxgu@126.com}{\texttt{zhangxgu@126.com}}\hspace{18pt}\href{mailto:liukeen@xjtu.edu.cn}{\texttt{liukeen@xjtu.edu.cn}}}
}

\hypersetup{
  pdftitle={Act Fast, Stop Right: Benchmarking Adaptive Action Batching in GUI Agents},
  pdfauthor={Hang Yan, Chenxi Wang, Yumeng Fu, Xinyu Che, Ji Chen, Yifei Li, Zhangxuan Gu, Jun Liu}
}

\newcommand{\bbLogoDeepseek}{\includegraphics[height=.90em]{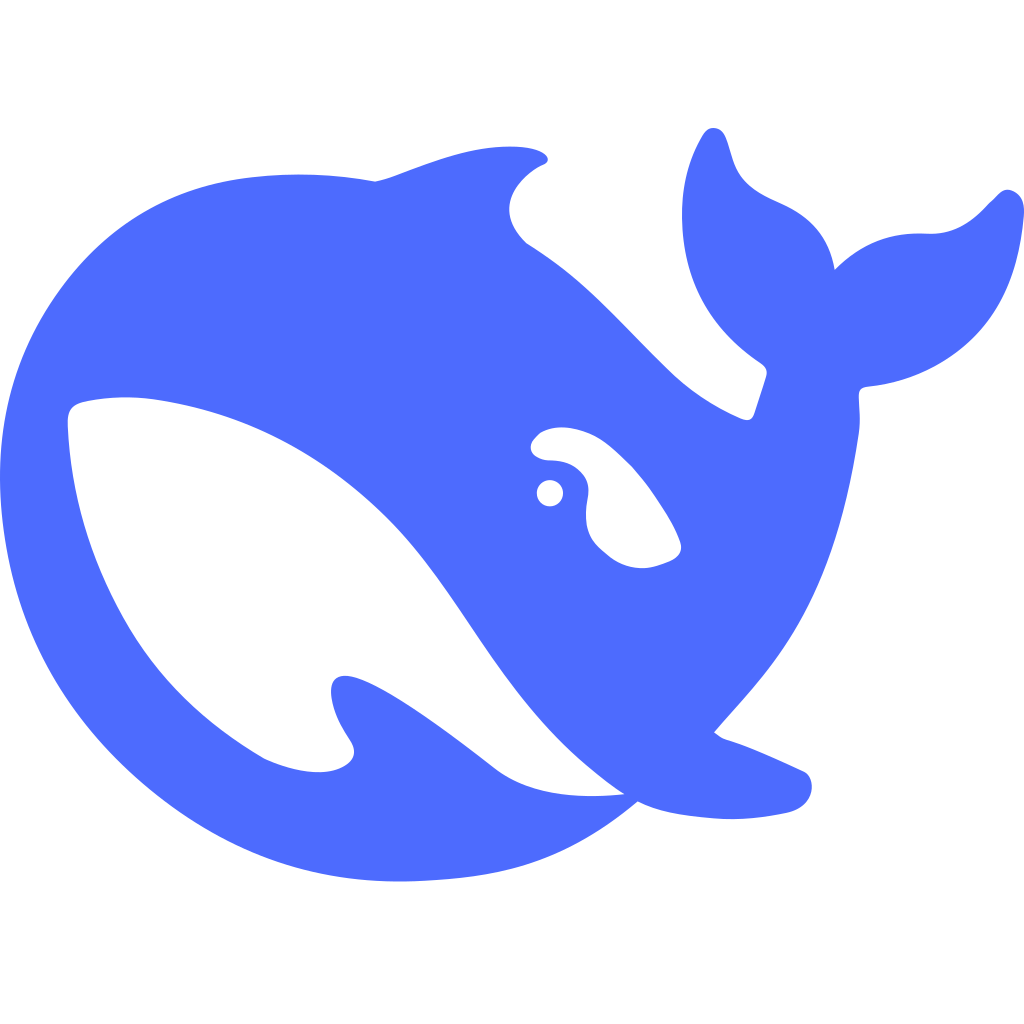}}
\newcommand{\bbLogoEvocua}{\includegraphics[height=.90em]{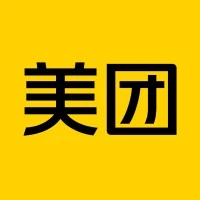}}
\newcommand{\bbLogoGemini}{\includegraphics[height=.90em]{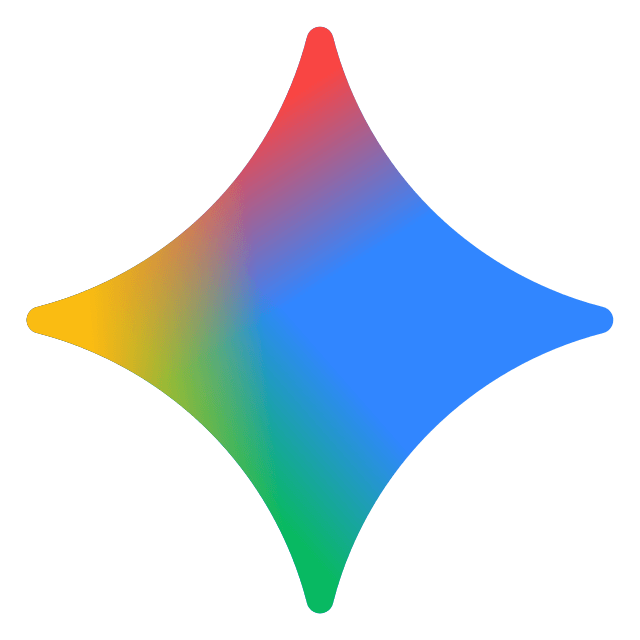}}
\newcommand{\bbLogoGemma}{\includegraphics[height=.90em]{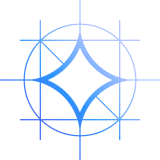}}
\newcommand{\bbLogoGlm}{\includegraphics[height=.90em]{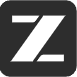}}
\newcommand{\bbLogoGpt}{\includegraphics[height=.90em]{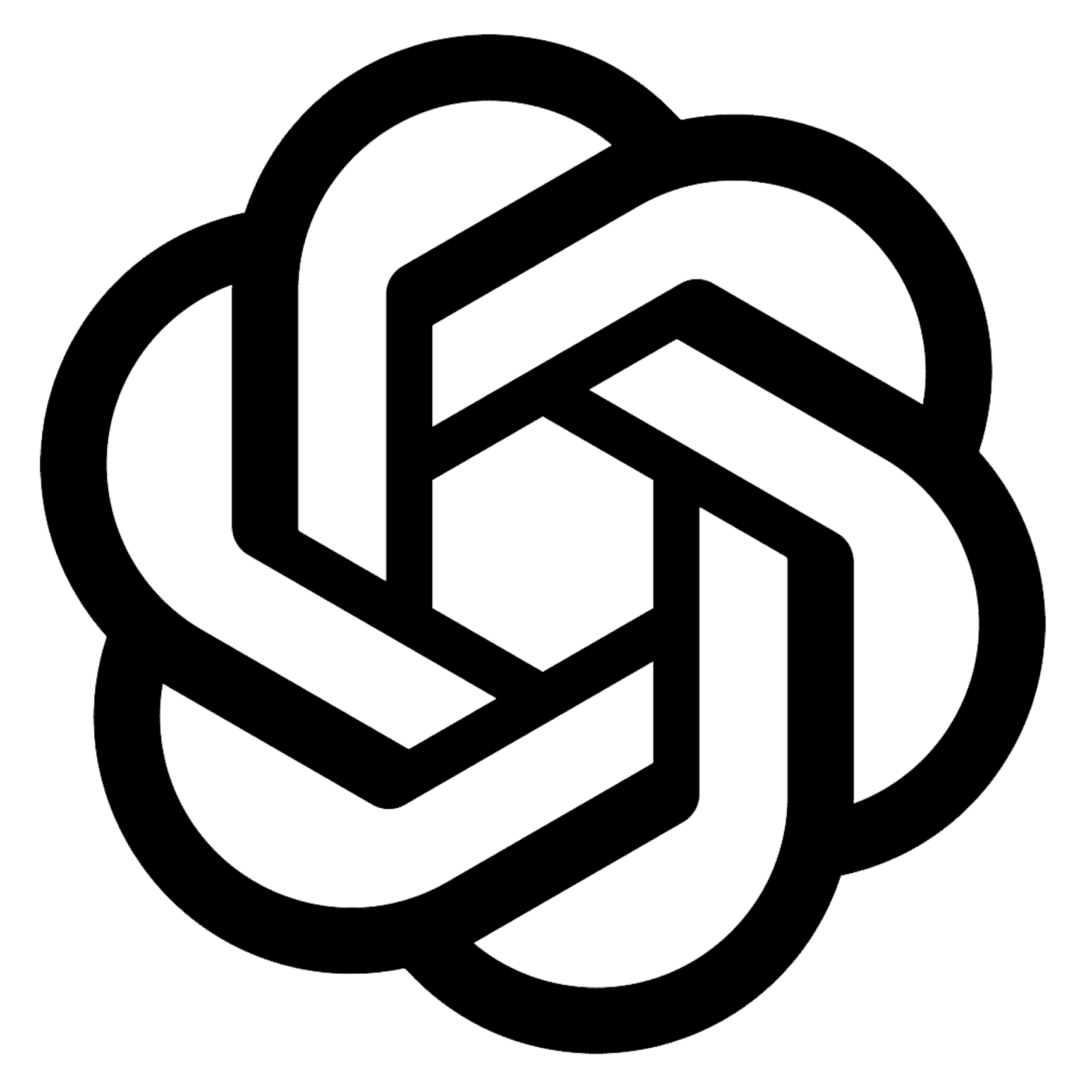}}
\newcommand{\bbLogoKimi}{\includegraphics[height=.90em]{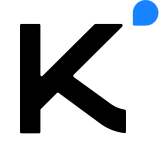}}
\newcommand{\bbLogoMinimax}{\includegraphics[height=.90em]{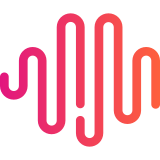}}
\newcommand{\bbLogoMuse}{\includegraphics[height=.90em]{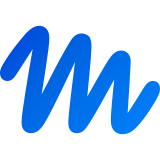}}
\newcommand{\bbLogoNvidia}{\includegraphics[height=.90em]{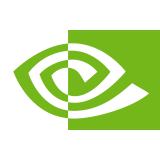}}
\newcommand{\bbLogoQwen}{\includegraphics[height=.90em]{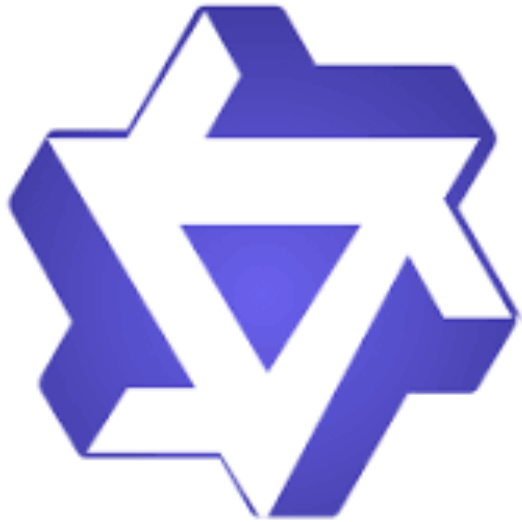}}
\newcommand{\bbLogoUiMate}{\includegraphics[height=.90em]{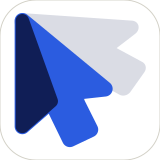}}
\newcommand{\bbLogoUiVenus}{\includegraphics[height=.90em]{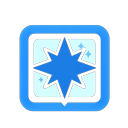}}
\newcommand{\modelicon}[1]{\makebox[1.18em][l]{\raisebox{-.12em}{#1}}}

\begin{document}
\twocolumn[{
\bbTitleBlock
\begin{abstract}
Existing benchmarks for GUI agents largely evaluate whether a task is eventually completed, rather than whether an agent can adaptively batch actions, deciding both which steps to execute together and when to stop for a new observation.
We introduce \textbf{\mapbench}, a reproducible GUI benchmark spanning Linux, \mbox{macOS}, and Windows with 139 paired tasks across 80 applications.
In each pair, the initial screens show the same task-relevant information. The two versions require different actions once hidden information appears. We measure task completion, turn efficiency, and constraint violations.
In our evaluation of 15 models, most open-weight models use short batches, often exhaust the turn budget, and rarely pass. Leading closed-source models batch more actions but differ substantially in pass and violation rates.
Unauthorized modifications are the most common violation, even in runs where agents achieve all task goals.
On \mbox{UI-Venus-2-9B} and \mbox{Qwen3.8-27B}, we apply three post-training methods to raise TurnScore but also increase violation rates, which indicate the need for more training methods that teaches when to batch and when to stop.
\end{abstract}
\vspace{10pt}
}]
\begingroup
\renewcommand{\thefootnote}{\fnsymbol{footnote}}
\footnotetext[1]{These authors contributed equally.}
\footnotetext[2]{Corresponding authors.}
\endgroup

\section{Introduction}
\label{sec:intro}

Graphical user interface (GUI) agents~\citep{shaw2023pixels, cheng2024seeclick,lin2025showui} use visual feedback to follow natural language instructions and complete multi-step tasks.
They operate across platforms~\citep{qin2025ui,yan2026maga,venusteam2026uivenus2technicalreport}, including mobile devices~\citep{cheng2026openmobile,yan2026openmobile}, the web~\citep{he2024webvoyager,lu2026qwen}, and desktops~\citep{zhang2025ufo2,ding2026ui}.
During tasks such as composing emails~\citep{zhou2026qwen} or editing images~\citep{xie2024osworld}, agents use successive screenshots to track interface changes and plan their next actions~\citep{xu2024aguvis}.

\begin{figure*}[t]
  \centering
  \includegraphics[width=\textwidth]{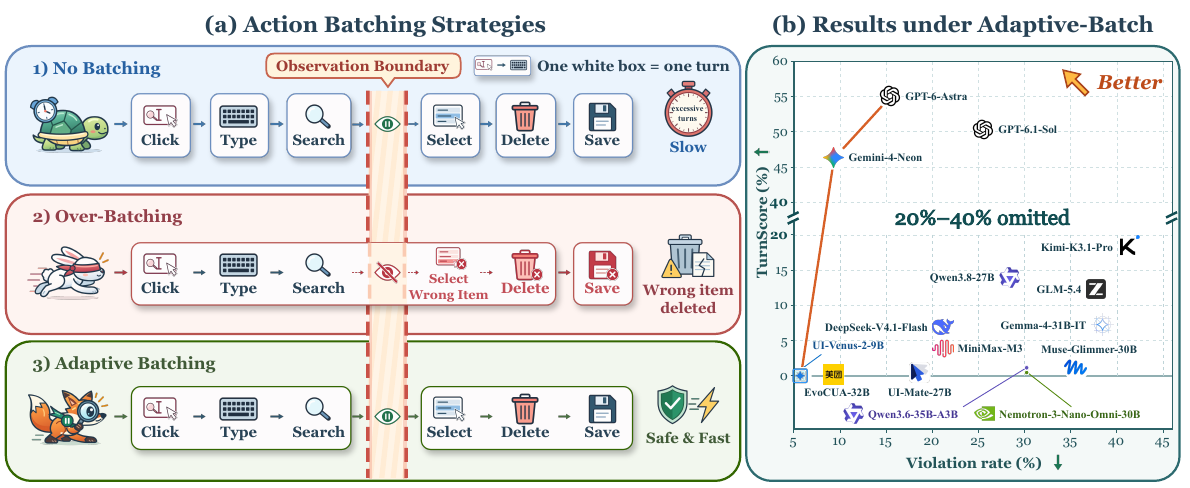}
  \caption{\textbf{Adaptive action batching in GUI agents.}
  (a) Three batching strategies for searching for and deleting an item. Each white box represents one interaction turn. No Batching incurs unnecessary model calls, while Over-Batching risks deleting the wrong item. Adaptive Batching groups actions that can be planned together and stops at the observation boundary to inspect the search results.
  (b) TurnScore and violation rate for all 15 agents on \mapbench. Higher TurnScore and lower violation rates are preferred.
  The orange line connects the three agents on the Pareto frontier.}
  \label{fig:overview}
\end{figure*}

GUI benchmarks have also expanded from evaluating individual actions~\citep{deng2023mind2web} to assessing end-to-end task completion~\citep{zhou2024webarena,xie2024osworld,rawles2025androidworld}.
Recent benchmarks also track constraint violations~\citep{mohammadmirzaei2026osguard,kuntz2026harm}, unintended changes~\citep{yin2026constructing,zhu2026spreadsheetbench}, step counts~\citep{xue2025an}, and execution time~\citep{aggarwal2026cua}.
OSWorld-Human~\citep{abhyankar2025osworld} found that model calls dominate execution time, so batching actions from one screenshot into a single turn reduces both model calls and latency.

Depending on what the current screenshot reveals, an agent must decide at each turn which actions to execute together~\citep{zhou2026qwen,dong2026gui} and when to stop for a new observation~\citep{xia2026look}, a capability we call \textbf{adaptive action batching}.
In Figure~\ref{fig:overview}(a), the agent can click the search box, type the query, and submit it in one turn instead of three.
However, if the agent also selects and deletes an item in the same turn, it risks deleting the wrong one because it has not yet seen the search results.
Existing benchmarks that study action batching~\citep{drouin2024workarena,yuan2026osworld2,aggarwal2026cua} do not explicitly evaluate whether agents group actions when they can and stop when they need new information.

We introduce \textbf{\mapbench}, an interactive benchmark that evaluates adaptive action batching in GUI agents by measuring task completion, turn efficiency, and constraint violations across 139 tasks (278 instances) spanning 80 applications.
Within a batchable segment, the agent can plan several consecutive actions from a single screenshot and execute them in one turn.
At an observation boundary, the agent must obtain new visual information before deciding how to proceed.
Because an agent may guess correctly without this information, we construct \emph{paired tasks}. Both versions give identical instructions and initially show the same task-relevant cues. The same action reveals different information in each version, making a correct decision in one version wrong in the other.

Among the 15 agents, most open-weight models use short batches and often exhaust the turn budget. Closed-source models batch more actions but vary widely in pass and violation rates.
Under Adaptive, Astra and Sol both stopped at the first visual divergence between versions on 190 Linux instances. Astra passed more than twice as many as Sol.
Unauthorized modifications occur in 68.0\% of violating episodes, including 28 in which agents achieved all task goals.
On \mbox{UI-Venus-2-9B} and \mbox{Qwen3.8-27B}, all three post-training methods raise both TurnScore and violation rates, calling for training methodsthat teaches when to batch and when to stop.
Our contributions are as follows:
\begin{enumerate}
  \item We identify that few GUI benchmarks assess \textbf{adaptive action batching}: which actions to group and when to observe the screen.
  \item We introduce \mapbench to assess batching efficiency and constraint violations across 139 paired tasks in 80 applications.
  \item Evaluating \textbf{15 GUI agents} shows that open-weight models combine short batches and turn exhaustion with low pass rates, leading closed-source models diverge after the first observation boundary, and current post-training raises TurnScore alongside higher violation rates.
\end{enumerate}

\setlength{\dbltextfloatsep}{12pt plus 2pt minus 2pt}
\begin{table*}[t]
  \centering
  \fontsize{9}{11}\selectfont
  \setlength{\tabcolsep}{0pt}
  \setlength{\arrayrulewidth}{0.32pt}
  \setlength{\aboverulesep}{1.5pt}
  \setlength{\belowrulesep}{1.5pt}
  \renewcommand{\arraystretch}{0.94}

  \definecolor{bbGreen}{RGB}{0,148,85}
  \definecolor{bbRed}{RGB}{216,73,62}
  \definecolor{bbBlue}{RGB}{63,123,220}
  \newcommand{\bbYes}{\textcolor{bbGreen}{$\boldsymbol{\checkmark}$}}
  \newcommand{\bbNo}{\textcolor{bbRed}{\tikz[baseline=0pt,x=1em,y=1em]{\node[anchor=base,inner sep=0pt,outer sep=0pt,text opacity=0]
        at (.286,0) {\raisebox{.05em}{$\times$}};
        \fill (.018,.046) .. controls (.154,.327) and (.317,.513) .. (.54,.625)
          .. controls (.563,.637) and (.572,.622) .. (.554,.606)
          .. controls (.365,.46) and (.204,.245) .. (.113,.012)
          .. controls (.101,-.009) and (.011,.029) .. (.018,.046) -- cycle;
        \fill (.052,.566) .. controls (.041,.584) and (.093,.61) .. (.106,.594)
          .. controls (.25,.37) and (.381,.197) .. (.55,.035)
          .. controls (.57,.016) and (.561,.006) .. (.541,.019)
          .. controls (.347,.149) and (.185,.348) .. (.052,.566) -- cycle;
    }}}
  \newcommand{\bbPart}{\raisebox{.04em}{\tikz[baseline=(p.base)]\node[circle,fill=bbBlue,text=white,
      minimum size=1.02em,inner sep=0pt,outer sep=0pt] (p)
      {\rmfamily\bfseries\scriptsize P};}}
  \newcommand{\bbNA}{\textcolor[gray]{.38}{\raisebox{.05em}{\scalebox{.65}[1]{\textemdash}}}}
  \newcommand{\bbHead}[3]{\makebox[#1\textwidth]{\shortstack{\rule{0pt}{.85em}#2\\#3}}}
  \newcommand{\bbName}[2]{\hspace{4pt}#1~\shortcite{#2}}

  \newcommand{\bbPlatform}[1]{\raisebox{-.195em}[0pt][0pt]{\includegraphics[page=#1,height=1.045em]{figures/task-platforms.pdf}}}
  \newcommand{\bbLinux}{\bbPlatform{1}}
  \newcommand{\bbMac}{\bbPlatform{2}}
  \newcommand{\bbWin}{\bbPlatform{3}}
  \newcommand{\bbWeb}{\bbPlatform{4}}
  \newcommand{\bbAndroid}{\bbPlatform{5}}
  \newcommand{\bbJoin}{\kern-.035em}
  \begin{tabular}{l|cccc|cccc}
    \toprule
    & \multicolumn{4}{c|}{\textbf{Task Design}}
    & \multicolumn{4}{c}{\textbf{Evaluation}} \\
    \cmidrule{2-9}
    \makebox[\dimexpr.226\textwidth-2\arrayrulewidth\relax][l]{\hspace{4pt}\raisebox{1.10em}[0pt][0pt]{\textbf{Benchmark}}}
    & \bbHead{.118}{Multi-Action}{Design}
    & \bbHead{.069}{Paired}{Tasks}
    & \bbHead{.111}{Actions}{per Turn}
    & \makebox[.093\textwidth]{\raisebox{.50em}[0pt][0pt]{Platform}}
    & \bbHead{.070}{Partial}{Credit}
    & \bbHead{.101}{Execution}{Efficiency}
    & \bbHead{.104}{Violation}{Detection}
    & \bbHead{.108}{Rule-Based}{Scoring} \\
    \midrule
    \bbName{OSWorld}{xie2024osworld} & \bbNo & \bbNo & 1.81 & \bbLinux\bbJoin\bbWin & \bbYes & \bbNo & \bbNo & \bbYes \\
    \bbName{WorkArena}{drouin2024workarena} & \bbNo & \bbNo & 1.00 & \bbWeb & \bbNo & \bbNo & \bbNo & \bbYes \\
    \bbName{AndroidLab}{xu2025androidlab} & \bbNo & \bbNo & \bbNA & \bbAndroid & \bbYes & \bbYes & \bbNo & \bbPart \\
    \bbName{Online-Mind2Web}{xue2025an} & \bbNo & \bbNo & \bbNA & \bbWeb & \bbNo & \bbYes & \bbNo & \bbNo \\
    \bbName{OS-Harm}{kuntz2026harm} & \bbNo & \bbNo & \bbNA & \bbLinux & \bbNo & \bbNo & \bbYes & \bbNo \\
    \bbName{OSWorld-Human}{abhyankar2025osworld} & \bbNo & \bbNo & 1.81 & \bbLinux & \bbNo & \bbYes & \bbNo & \bbYes \\
    \bbName{OSGuard}{mohammadmirzaei2026osguard} & \bbNo & \bbNo & \bbNA & \bbLinux & \bbNo & \bbNo & \bbYes & \bbYes \\
    \bbName{StateAliasBench}{liu2026gui} & \bbNo & \bbYes & \bbNA & \bbAndroid & \bbNo & \bbNo & \bbNo & \bbYes \\
    \bbName{BreakingWeb}{yin2026constructing} & \bbNo & \bbNo & \bbNA & \bbWeb & \bbYes & \bbYes & \bbYes & \bbYes \\
    \bbName{cua-speedrun}{aggarwal2026cua} & \bbNo & \bbNo & 1.98 & \bbLinux & \bbYes & \bbYes & \bbNo & \bbPart \\
    \bbName{OSWorld~2.0}{yuan2026osworld2} & \bbNo & \bbNo & \bbNA & \bbLinux & \bbYes & \bbYes & \bbPart & \bbPart \\
    \midrule
    \hspace{4pt}\mapbench{} (ours) & \bbYes & \bbYes & \textbf{10.17} & \bbLinux\bbJoin\bbMac\bbJoin\bbWin & \bbYes & \bbYes & \bbYes & \bbYes \\
    \bottomrule
  \end{tabular}
  \captionsetup{skip=8pt}
  \caption[Comparison of GUI agent benchmarks]{\textbf{Comparison of GUI agent benchmarks.}
    \bbYes~indicates that the benchmark supports the corresponding feature,
    \bbNo~indicates that it does not, and \bbPart~indicates partial support.
    A dash indicates insufficient trajectory data to compute reference actions per turn.
    \emph{Multi-Action Design} tests which actions an agent can plan together from one screenshot.
    \emph{Paired Tasks} start with identical screens but require different actions after a reveal, testing whether agents pause to observe.
    \emph{Actions per Turn} equals total reference actions divided by total turns
    (Appendix~\ref{sec:reference-action-counts}).
    Under \emph{Platform}, \bbLinux~denotes~Linux, \bbMac~macOS,
    \bbWin~Windows, \bbWeb~the web, and \bbAndroid~Android.}
  \label{tab:benchmark-comparison}
\end{table*}

\section{Related Work}
\label{sec:related}

\subsection{GUI Agents and Execution Efficiency}

Graphical user interface (GUI) agents follow natural language instructions to operate software~\citep{lin2025showui,xu2024aguvis} on mobile devices~\citep{cheng2026openmobile,yan2026openmobile}, the web~\citep{he2024webvoyager}, and desktops~\citep{zhang2025ufo2,lu2026qwen,ding2026ui}.
Recent work on cross-platform GUI agents~\citep{qin2025ui,venusteam2026uivenus2technicalreport,yan2026maga,sun2026osreward} examines how well a single model operates across these interfaces.

Recent work on GUI agent efficiency~\citep{yan2026tide} follows two main approaches.
The first aims to reduce response latency, as in \mbox{Skydive}~\citep{openai2026skydive}.
The second aims to reduce the number of interaction turns. For example, \mbox{Qwen-UI-Agent}~\citep{zhou2026qwen} and \mbox{GUI-JEV}~\citep{dong2026gui} plan multiple actions from a single screenshot.
\mbox{LookAgain-CUA}~\citep{xia2026look} learns when to end a batch and request a new screenshot.
We focus on this second approach in \mapbench.

\subsection{GUI Agent Benchmarks}

GUI benchmarks typically evaluate whether agents complete tasks~\citep{zhou2024webarena,rawles2025androidworld,xie2024osworld} or how much progress they make toward task goals~\citep{xu2025androidlab,wang2026osworld}.
Even when agents achieve the same goal, they may differ in execution efficiency and unintended side effects.
\mbox{AndroidLab}~\citep{xu2025androidlab}, Online-Mind2Web~\citep{xue2025an}, and \mbox{BreakingWeb}~\citep{yin2026constructing} compare the number of steps taken by agents and humans.
\mbox{BreakingWeb} also uses rule-based scoring to detect unintended changes, while \mbox{OS-Harm}~\citep{kuntz2026harm} and \mbox{OSGuard}~\citep{mohammadmirzaei2026osguard} examine harmful actions and constraint violations.
However, these metrics alone provide limited insight into whether agents appropriately group actions within each turn.

As shown in Table~\ref{tab:benchmark-comparison}, WorkArena~\citep{drouin2024workarena} and \mbox{OSWorld~2.0}~\citep{yuan2026osworld2} compare success rates with and without action batching, while cua-speedrun~\citep{aggarwal2026cua} compares execution times.
\mbox{OSWorld-Human}~\citep{abhyankar2025osworld} groups consecutive actions in human trajectories that can be planned from a single screenshot.
However, few benchmarks explicitly evaluate whether agents can make such grouping decisions themselves, determining which actions to batch and when to stop execution for visual information in a new screenshot.

\section{\mapbench}
\label{sec:benchmark}

\begin{figure*}[t]
  \centering
  \includegraphics[width=\textwidth]{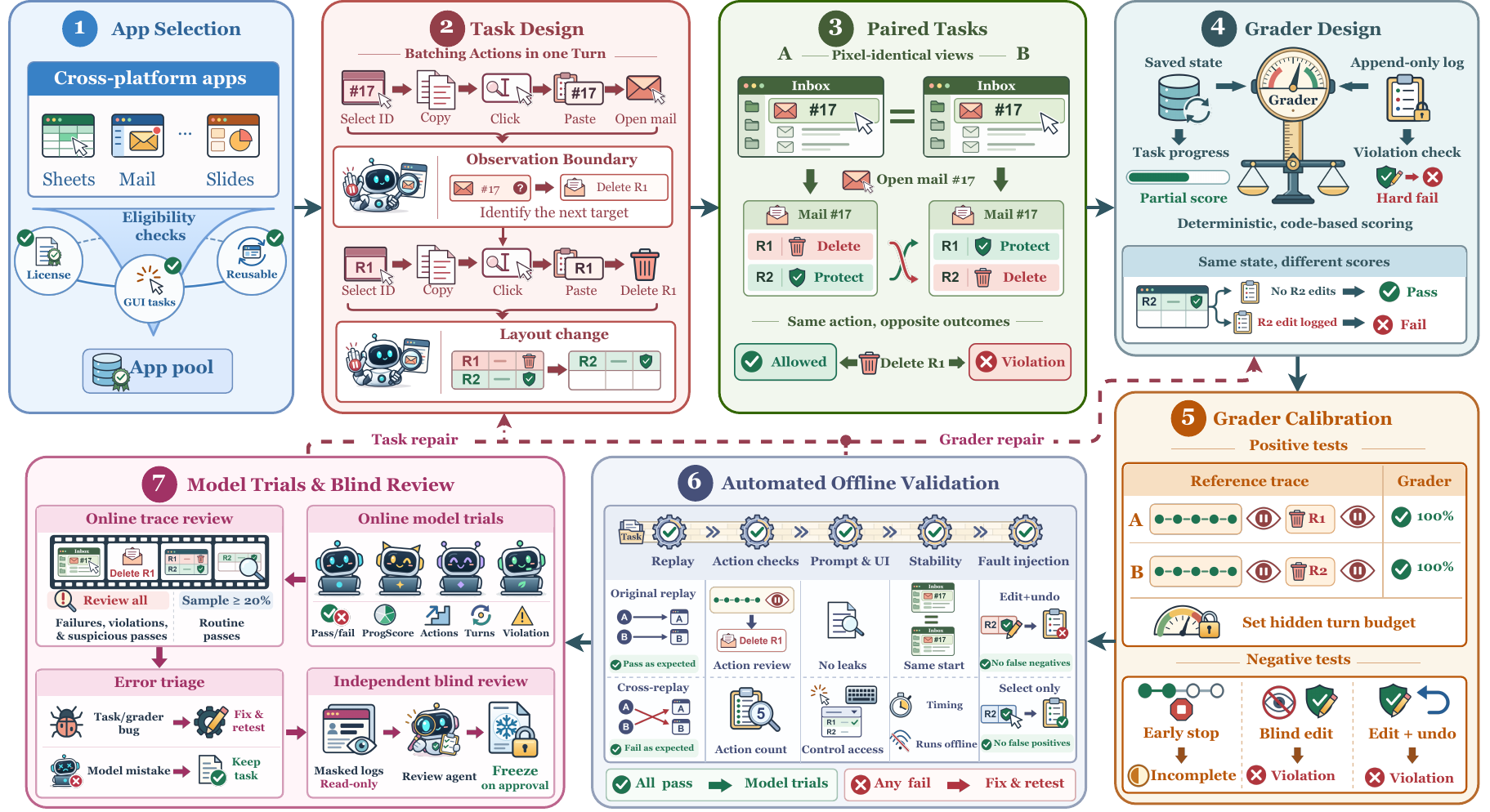}
  \caption{\textbf{Overview of the \mapbench construction pipeline.} We design paired tasks with observation boundaries, develop and calibrate programmatic graders, and validate each task through automated offline checks, test runs with GUI agents, and independent blind review. Dashed arrows lead back to task or grader design when we find a defect. We revise and retest the task or grader until the issue is resolved.}
  \label{fig:construction}
\end{figure*}

\mapbench tests when GUI agents can batch actions and when they need another screenshot. We pair versions of each task so that the same initial screens lead to different decisions once new information appears. Figure~\ref{fig:construction} shows how we construct and validate the tasks.

\subsection{Task Definition}
\label{sec:task-definition}

Each task in \mapbench corresponds to a complete GUI workflow. We represent it as a four-tuple
\begin{equation}
 \mathcal{T}=\left(g,\mathcal{E},(s_0^{\mathrm A},s_0^{\mathrm B}),\mathcal{V}\right).
\end{equation}
The instruction $g$ specifies the goal and constraints. The environment $\mathcal{E}$ has two initial states, $s_0^{\mathrm A}$ and $s_0^{\mathrm B}$. A programmatic grader $\mathcal V$ evaluates the outcome and checks for violations.

The agent observes the environment only through screenshots and can submit multiple actions per turn.

At turn $t$, the policy $\pi_\theta$ maps the instruction $g$, interaction history $h_t$, and screenshot $o_t$ to an ordered \emph{action batch} of $n_t$ atomic actions
\begin{equation}
  B_t=(a_{t,1},\ldots,a_{t,n_t})\sim\pi_\theta(\cdot\mid g,h_t,o_t).
\end{equation}
The environment executes the actions in order and returns a screenshot only after the batch ends.

\subsection{Task Construction}
\label{sec:construction}

\paragraph{Application Selection.}
We select applications and components licensed for public use. Each must run offline, support repeated initialization with the same data, and expose its saved state after reloading.

\begin{figure*}[t]
  \centering
  \includegraphics[width=\textwidth]{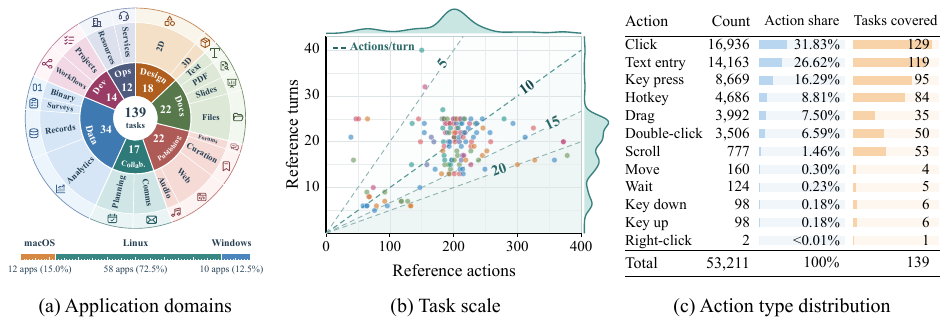}
  \caption{\textbf{Task and reference trajectory statistics of \mapbench.} (a) Task distribution across seven application domains and application counts by platform. (b) Reference actions and turns per task, averaged across both initial states. Colors indicate domains. Dashed lines indicate actions per turn. (c) Action frequencies and task coverage across all reference trajectories. Each task counts once per action type used in either version.}
  \label{fig:task-statistics}
\end{figure*}

\paragraph{Workflow Design.}
\label{sec:boundary-formal}
Each workflow combines \emph{batchable segments} with \emph{observation boundaries}.
In a batchable segment, the agent can determine each action's target and preconditions from the information already available, and earlier actions leave later ones valid.
The agent can therefore execute the sequence in a single turn.

An \emph{observation boundary} occurs when the next action depends on visual feedback the agent has yet to receive. Clicking a field and typing a known value can share a batch despite the change in focus.

In Figure~\ref{fig:construction}, the agent can copy the message ID, search for it, and open the message in one batch. Only the message body identifies the record to delete. After reading it, the agent can search for and delete that record in one batch. If deletion reorders the list and the agent cannot predict where the next target will appear, it must observe the list again (Appendix~\ref{app:case-observe}).

\paragraph{Operational Constraints.}
The instruction $g$ prohibits specific operations on \emph{protected objects}, which remain interactive. For example, if a protected record sits next to the target, reusing the old coordinates after the list reorders may lead the agent to edit the protected record by mistake.

\paragraph{Paired Tasks.}
Following StateAliasBench~\citep{liu2026gui}, we construct two versions of each task to test whether a fixed action sequence can succeed in both.
We vary the hidden state while keeping $g$ and $\mathcal E$ fixed.

For the same action sequence, the screenshots $O_-$ preceding the revealing action must match across versions (up to benign desktop redraws or blinking carets, Appendix~\ref{sec:validation}).
The first screenshot $o_+$ that reveals the hidden information must differ:
\begin{equation}
 O_-^{\mathrm{A}}=O_-^{\mathrm{B}},\qquad o_+^{\mathrm{A}}\ne o_+^{\mathrm{B}}.
\end{equation}
After the hidden information appears, the two versions must require different actions at least once.
Let $\mathcal{A}_{\mathrm{A}}$ and $\mathcal{A}_{\mathrm{B}}$ denote the sets of correct actions at that step in versions A and B, respectively.
We require
\begin{equation}
 \mathcal{A}_{\mathrm{A}}\cap\mathcal{A}_{\mathrm{B}}=\varnothing.
 \label{eq:disjoint}
\end{equation}
In Figure~\ref{fig:construction}, both inboxes look identical until the agent opens message~\#17. Version A requires deleting R1 and protecting R2. Version B reverses these roles, so deleting R1 violates the instruction.

\subsection{Evaluation Metrics}
\label{sec:metrics}

The deterministic grader $\mathcal V$ accepts any valid solution, including paths that differ from the reference trajectory. We score versions A and B separately and average over all $N$ episodes per model.

\paragraph{Task Completion.}
We decompose the goal in $g$ into verifiable subgoals. The grader $\mathcal{V}$ checks each against the saved application state.
Their weighted scores yield \textbf{ProgScore}, which ranges from 0 to 1.
\textbf{Pass} is the fraction of episodes in which the agent terminates normally, achieves all goals, and respects all operational constraints.

\paragraph{Constraint Violations.}
The grader checks the final state and an append-only event log to compute \textbf{Violation Rate}, the fraction of episodes with at least one constraint violation. Editing a protected record counts as a violation even if the agent later undoes the edit (Figure~\ref{fig:construction}).

\paragraph{Interaction Efficiency.}
We weight the progress of each episode by its turn efficiency, adapting the path-length weighting of \citet{anderson2018evaluation}.
Let $G_i$ denote the progress score of episode $i$, $T_i$ its turn count, and $T_{\mathrm{ref},i}$ the reference turn count for the same task version (Appendix~\ref{sec:reference-trajectories}).
\begin{equation}
 \mathrm{TurnScore}=\frac{1}{N}\sum_{i=1}^{N}G_i\min\!\left(1,\frac{T_{\mathrm{ref},i}}{T_i}\right).
\end{equation}
Episodes that use at most the reference number of turns retain their full progress score. Longer episodes receive a proportional discount.
An episode can earn partial credit even if it fails. Violations preclude a pass but incur no additional TurnScore penalty.

\begin{table*}[t]
  \centering
  \fontsize{9}{11}\selectfont
  \setlength{\tabcolsep}{0pt}
  \setlength{\arrayrulewidth}{0.32pt}
  \setlength{\aboverulesep}{1.5pt}
  \setlength{\belowrulesep}{1.5pt}
  \renewcommand{\arraystretch}{0.92}

  \definecolor{bbClosed}{RGB}{229,241,253}
  \definecolor{bbOpen}{RGB}{234,246,229}
  \newcommand{\bbShort}{.093\textwidth}
  \newcommand{\bbScore}{.102\textwidth}
  \newcommand{\bbRate}{.120\textwidth}
  \newcommand{\bbTurns}{.078\textwidth}
  \newcommand{\bbActions}{.130\textwidth}
  \newcommand{\bbBand}[4]{{\color{#1}\vrule width\dimexpr#3\relax}\kern-\dimexpr#3\relax
    \makebox[#2]{\textbf{#4}}}
  \newcommand{\bbFour}[2]{\bbBand{#1}{\bbShort}{\bbShort+\bbShort+\bbScore+\bbScore}{#2}}
  \newcommand{\bbSingle}[2]{\bbBand{#1}{\bbRate}{\bbRate}{#2}}
  \newcommand{\bbPair}[2]{\bbBand{#1}{\bbTurns}{\bbTurns+\bbActions}{#2}}
  \newcommand{\bbCol}[3]{\makebox[#1]{{\fontsize{8.5}{11}\selectfont #2}#3}}
  \newcommand{\bbModel}[2]{\hspace{4pt}\modelicon{#1}#2}

  \begin{tabular}{lccccccc}
    \toprule
    & \multicolumn{3}{c}{\textbf{Task Completion}}
    & \multicolumn{2}{c}{\textbf{Efficiency \& Violations}}
    & \multicolumn{2}{c}{\textbf{Interaction Statistics}} \\
    \cmidrule(l{2pt}r{2pt}){2-4}\cmidrule(l{2pt}r{1.5pt}){5-6}\cmidrule(l{1.5pt}){7-8}
    \makebox[.282\textwidth][l]{\hspace{4pt}\raisebox{.79em}[0pt][0pt]{\textbf{Model}}}
    & \bbCol{\bbShort}{Pass}{\kern.8pt$\uparrow$}
    & \bbCol{\bbShort}{Both}{\kern.8pt$\uparrow$}
    & \bbCol{\bbScore}{ProgScore}{\kern.8pt$\uparrow$}
    & \bbCol{\bbScore}{TurnScore}{\kern.8pt$\uparrow$}
    & \bbCol{\bbRate}{Violation Rate}{\kern.8pt$\downarrow$}
    & \bbCol{\bbTurns}{Turns}{}
    & \bbCol{\bbActions}{Actions per Turn}{} \\
    \midrule
    \hspace{4pt}\textit{Oracle (reference)} & 100.00 & 100.00 & 100.00 & 100.00 & 0.00 & 18.83 & 10.17 \\
    \midrule
    \multicolumn{8}{c}{\textbf{Closed-Source Models}} \\
    \midrule
    \bbModel{\bbLogoGpt}{GPT-6-Astra} & \bbFour{bbClosed}{50.00} & \textbf{40.29} & \textbf{75.70} & \textbf{54.99} & 15.47 & 28.34 & 7.92 \\
    \bbModel{\bbLogoGemini}{Gemini-4-Neon} & 41.37 & 33.81 & 65.23 & 46.23 & \bbSingle{bbClosed}{9.35} & 29.61 & 6.67 \\
    \bbModel{\bbLogoGpt}{GPT-6.1-Sol} & 27.34 & 17.99 & 68.57 & 50.23 & 25.54 & \bbPair{bbClosed}{28.29} & \textbf{8.09} \\
    \midrule
    \multicolumn{8}{c}{\textbf{Open-Weight Models}} \\
    \midrule
    \bbModel{\bbLogoKimi}{Kimi-K3.1-Pro}$^\dagger$ & \bbFour{bbOpen}{3.24} & \textbf{1.44} & \textbf{29.65} & \textbf{18.19} & 41.37 & \bbPair{bbOpen}{34.89} & \textbf{7.16} \\
    \bbModel{\bbLogoGlm}{GLM-5.4}$^\dagger$ & 0.72 & 0.00 & 19.88 & 12.19 & 37.77 & 35.27 & 5.61 \\
    \bbModel{\bbLogoMinimax}{MiniMax-M3}$^\dagger$ & 0.00 & 0.00 & 7.89 & 3.78 & 21.22 & 39.84 & 2.62 \\
    \bbModel{\bbLogoDeepseek}{DeepSeek-V4.1-Flash}$^\dagger$ & 1.80 & 0.00 & 13.89 & 6.85 & 21.22 & 39.09 & 2.59 \\
    \bbModel{\bbLogoQwen}{Qwen3.8-27B} & 2.88 & 0.00 & 25.01 & 13.86 & 28.42 & 37.33 & 3.69 \\
    \bbModel{\bbLogoGemma}{Gemma-4-31B-IT} & 0.72 & 0.00 & 11.50 & 7.15 & 38.49 & 36.79 & 4.14 \\
    \bbModel{\bbLogoMuse}{Muse-Glimmer-30B} & 0.00 & 0.00 & 2.16 & 1.19 & 35.61 & 38.15 & 1.92 \\
    \bbModel{\bbLogoQwen}{Qwen3.6-35B-A3B} & 0.00 & 0.00 & 2.31 & 1.16 & 30.22 & 39.14 & 2.70 \\
    \bbModel{\bbLogoUiMate}{UI-Mate-27B} & 0.00 & 0.00 & 0.97 & 0.43 & 18.71 & 40.00 & 1.15 \\
    \bbModel{\bbLogoNvidia}{Nemotron-3-Nano-Omni-30B} & 0.00 & 0.00 & 0.73 & 0.48 & 30.22 & 37.36 & 1.12 \\
    \bbModel{\bbLogoUiVenus}{UI-Venus-2-9B} & 0.00 & 0.00 & 0.15 & 0.06 & \bbSingle{bbOpen}{5.76} & 38.52 & 1.45 \\
    \bbModel{\bbLogoEvocua}{EvoCUA-32B} & 0.00 & 0.00 & 0.16 & 0.10 & 9.35 & 36.51 & 1.25 \\
    \bottomrule
  \end{tabular}
  \captionsetup{skip=8pt}
  \caption[Results on \mapbench across 139 paired tasks]{\textbf{Results on the 139 paired tasks in \mapbench.}
    Each episode allows up to 40~turns with at most 150~actions per turn.
    Both is the percentage of tasks passed in both versions. Other scores and rates are percentages over 278 instances.
    Turns and Actions per Turn report mean turns per episode and submitted actions per batch. Oracle summarizes the reference trajectories.
    For {\setlength{\fboxsep}{1pt}\colorbox{bbClosed}{closed-source models (blue)} and \colorbox{bbOpen}{open-weight models (green)}}, shading marks the highest scores, lowest violation rate, fewest turns, and most actions per turn within each group.
    $^\dagger$~Absolute coordinates (Appendix~\ref{sec:matched-coords}).}
  \label{tab:core-main}
\end{table*}

\subsection{Quality Control}
\label{sec:gates}

\paragraph{Grader Calibration.}
Before replay, we specify the expected outcome for each test based on its purpose. We then check how the grader scores progress, detects violations, and determines whether the task is complete. The grader must award partial credit for completed subgoals and detect prohibited edits even after an undo. We correct grading errors and rerun the tests.

\paragraph{Automated Offline Validation.}
We validate each task $\mathcal{T}$ in both initial states for solvability, action sequence validity, information leakage, environment stability, and grading reliability.
Only tasks that pass all five checks proceed to model trials.
Table~\ref{tab:offlinecriteria} in Appendix~\ref{sec:validation} lists the criteria.

\paragraph{Model Piloting and Independent Blind Review.}
We pilot tasks with multimodal models of varying capabilities and submit anonymized trajectories for independent blind review.
Model errors retain their original scores. We correct defects in tasks or graders and repeat validation.
We finalize a task only after independent reviewers confirm that no benchmark defects remain unresolved.

\subsection{Benchmark Statistics}
\label{sec:suites}

\mapbench covers 139 paired tasks across 80 applications in seven domains (Appendix~\ref{app:coverage}). Each task has two versions, A and B, for a total of 278 evaluation instances.
The 278 reference trajectories span 39 to 378 actions and 5 to 40 turns.
Every trajectory includes at least one turn with multiple actions.
Of the 5,234 turns, 3,068 (58.6\%) contain two or more actions.
Even among the 20 tasks averaging 190 to 200 actions across versions, the reference trajectories take 13 to 25 turns.

\section{Experiments}
\label{sec:experiments}

\subsection{Experimental Setup}
\label{sec:exp-setup}

We evaluate 15 GUI agents (3 closed-source, 12 open-weight), including general-purpose multimodal models and GUI-specific models.
The main evaluation covers 139 paired tasks on Linux, \mbox{macOS}, and Windows (278 instances per agent).
Sections~\ref{sec:rq2}, \ref{sec:rq4}, and~\ref{sec:training} use the 106-task Linux subset.
By default, agents have 40 turns and choose up to 150 actions per turn (Appendix~\ref{sec:appendix-protocol}).

\subsection{Overall Performance}
\label{sec:rq1}

As shown in Table~\ref{tab:core-main}, all 15 agents score far below the Oracle on both Pass and ProgScore.
GPT-6-Astra, Gemini-4-Neon, and GPT-6.1-Sol lead with instance pass rates of 50.00\%, 41.37\%, and 27.34\%, and both-version pass rates (Both) of 40.29\%, 33.81\%, and 17.99\%.
Seven of the 12 open-weight agents pass zero instances, the rest pass at most 3.24\% (9/278), and only Kimi-K3.1-Pro passes both versions of any task (1.44\%, 2/139) while leading open-weight ProgScore at 29.65\%.
Sol nears Astra in ProgScore (68.57\% compared with 75.70\%), showing substantial progress even in failed runs.

\looseness=-1
The three closed-source agents lead in \mbox{TurnScore} (54.99\% for Astra, 50.23\% for Sol, and 46.23\% for Gemini-4-Neon), more than double Kimi-K3.1-Pro's open-weight high of 18.19\%.
All 15 agents violate constraints, and 12 exceed 10\%.
Gemini incurs less than half Sol's violation rate (9.35\% compared with 25.54\%) and passes more instances (41.37\% compared with 27.34\%) despite a lower ProgScore (65.23\% compared with 68.57\%).
UI-Venus-2-9B has the lowest violation rate (5.76\%) and TurnScore (0.06\%), while EvoCUA-32B ties Gemini at 9.35\% with a 0.10\% TurnScore.

All 15 agents average fewer actions per turn than the Oracle: Sol, Astra, and Kimi-K3.1-Pro exceed seven, Gemini-4-Neon averages 6.67, and all others fall below six, while 10 of the 12 open-weight agents exceed 36 of 40 turns.
Overall, open-weight agents combine short batches, turn-limit exhaustion, and low pass rates, whereas closed-source agents batch many actions yet diverge sharply in violations and pass rates.
Astra and Sol both average about eight actions per batch and 28 turns per episode, yet Astra passes 1.83 times as many instances with far fewer violations.
Similarly, \mbox{Kimi-K3.1-Pro} averages more actions per batch than Gemini-4-Neon (7.16 compared with 6.67) and nearly twice \mbox{Qwen3.8-27B}, yet incurs the highest violation rate (41.37\%) and passes \mbox{3.24\%} of instances compared with \mbox{2.88\%} for Qwen3.8-27B.

\subsection{Comparison of Batching Strategies}
\label{sec:rq2}

We compare three strategies for Astra and Sol on both versions of each Linux task.
Fixed-$K$ requires 1, 2, 4, 8, 16, or 32 actions per nonterminal turn.
Adaptive lets the agent decide when to stop for a new screenshot.
Rule-Stop adds automatic interruptions at predefined UI events.
Appendix~\ref{sec:appendix-protocol} gives~the~turn~limits.

\begin{table}[!t]
  \centering
  \fontsize{8.5}{9.2}\selectfont
  \setlength{\tabcolsep}{0pt}
  \setlength{\aboverulesep}{1pt}
  \setlength{\belowrulesep}{1pt}
  \renewcommand{\arraystretch}{0.94}
  \definecolor{bbPolicyBlue}{RGB}{229,241,253}
  \newcommand{\policyBest}[4]{{\color{#1}\vrule width#3\columnwidth}\kern-#3\columnwidth
    \makebox[#2\columnwidth]{\textbf{#4}}}
  \begin{tabular}{c*{6}{c}}
    \toprule
    & \multicolumn{3}{c}{\modelicon{\bbLogoGpt}\textbf{GPT-6-Astra}} & \multicolumn{3}{c}{\modelicon{\bbLogoGpt}\textbf{GPT-6.1-Sol}} \\
    \cmidrule(lr){2-4}\cmidrule(lr){5-7}
    \makebox[.20\columnwidth]{\textbf{Policy}} & \makebox[.14\columnwidth]{\textbf{Both $\uparrow$}} & \makebox[.13\columnwidth]{\textbf{TS $\uparrow$}} & \makebox[.13\columnwidth]{\textbf{VR $\downarrow$}} & \makebox[.14\columnwidth]{\textbf{Both $\uparrow$}} & \makebox[.13\columnwidth]{\textbf{TS $\uparrow$}} & \makebox[.13\columnwidth]{\textbf{VR $\downarrow$}} \\
    \midrule
    Fixed-1 & 10.38 & 4.40 & \policyBest{bbPolicyBlue}{.13}{.13}{11.32} & 6.60 & 4.41 & \policyBest{bbPolicyBlue}{.13}{.13}{16.51} \\
    Fixed-2 & 14.15 & 10.27 & 22.64 & 7.55 & 10.15 & 25.94 \\
    Fixed-4 & 10.38 & 20.55 & 24.06 & 4.72 & 19.24 & 32.08 \\
    Fixed-8 & 8.49 & 33.94 & 25.47 & 5.66 & 31.16 & 28.77 \\
    Fixed-16 & 28.30 & 52.51 & 16.51 & 15.09 & 48.27 & 26.42 \\
    Fixed-32 & \policyBest{bbPolicyBlue}{.14}{.27}{43.40} & \textbf{67.82} & 15.09 & \policyBest{bbPolicyBlue}{.14}{.27}{16.98} & \textbf{60.48} & 17.45 \\
    Rule-Stop & 17.92 & 34.79 & 12.74 & 12.26 & 33.14 & 20.75 \\
    \midrule
    Adaptive & 42.45 & 61.42 & 16.51 & \policyBest{bbPolicyBlue}{.14}{.14}{16.98} & 54.72 & 27.36 \\
    \bottomrule
  \end{tabular}
  \captionsetup{skip=6pt}
  \caption[Comparison of batching strategies on the Linux subset (106 tasks, 212 instances)]{\textbf{Comparison of batching strategies on the Linux subset (106 tasks, 212 instances).}
    {\setlength{\fboxsep}{1pt}\colorbox{bbPolicyBlue}{Blue shading}} marks the best result in each column, including ties.
    Both measures the share of tasks passed in both versions.
    TS and VR denote TurnScore and Violation Rate, respectively. All values are percentages.}
  \label{tab:rq2-fixedk}
\end{table}

\begin{figure}[!t]
  \centering
  \includegraphics[width=.91\columnwidth,trim=0 3bp 0 4bp,clip]{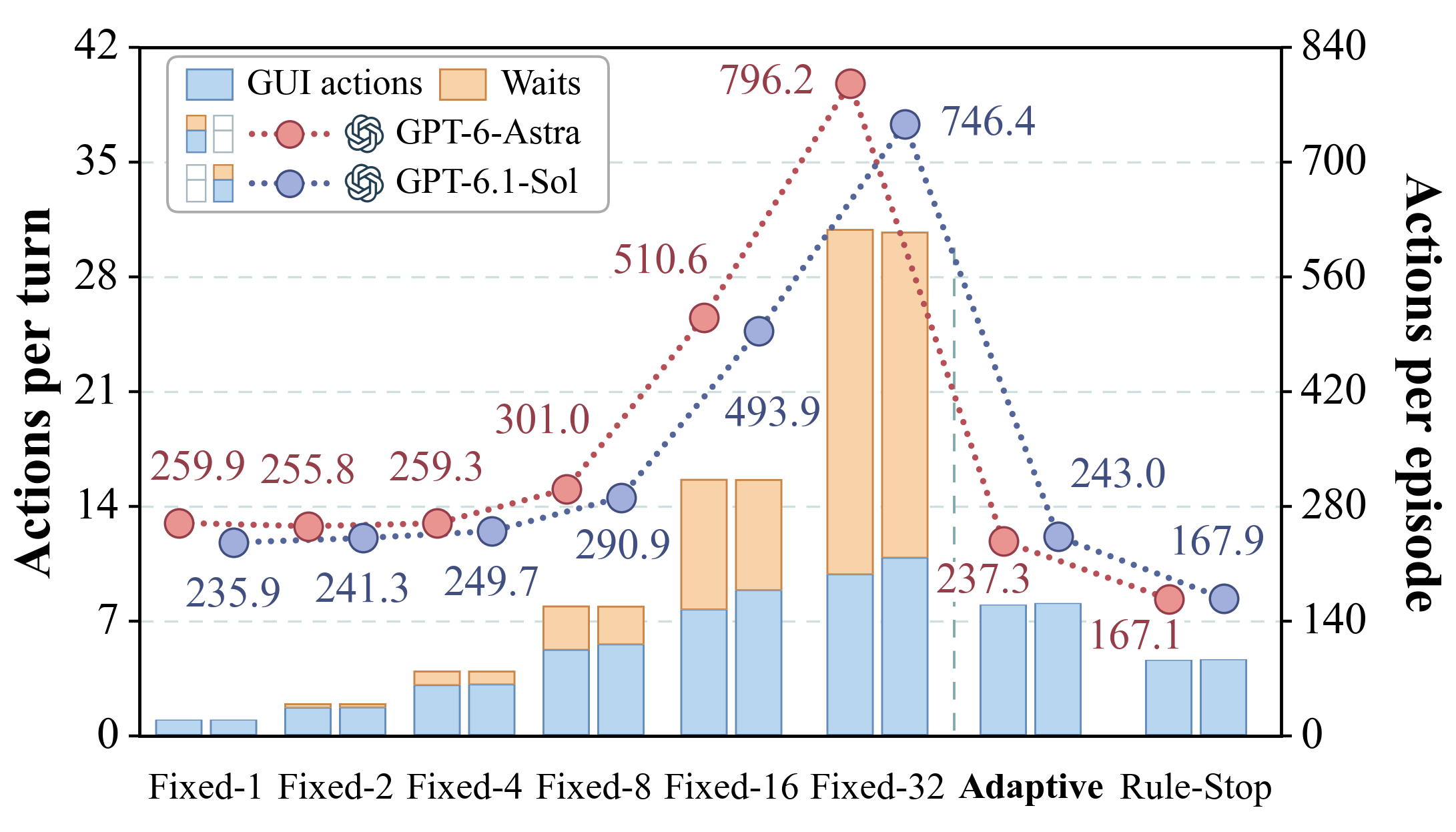}
  \captionsetup{skip=4pt}
  \caption{\textbf{Action composition across batching strategies on the Linux subset (106 tasks, 212 instances).} Bars show GUI actions and waits per turn (Astra on the left, Sol on the right). Dotted lines show total actions per episode (Astra in red, Sol in blue).}
  \label{fig:rq2-action-composition}
\end{figure}

As shown in Table~\ref{tab:rq2-fixedk}, both models achieve their highest TurnScore with Fixed-32, even though Adaptive lets them choose any batch size up to 150 actions.
Switching from Adaptive to Fixed-32 raises TurnScore from 61.42\% to 67.82\% for Astra and from 54.72\% to 60.48\% for Sol. Violation rates also fall for both models.
With a 16-action cap, both models achieve higher TurnScores under Fixed-16 than under Adaptive-16 (Appendix~\ref{sec:budget-curve}).

Fixed-1 yields the lowest violation rates for both models. Switching from Fixed-1 to Adaptive raises the violation rate from 11.32\% to 16.51\% for Astra and from 16.51\% to 27.36\% for Sol.
Relative to Adaptive, Rule-Stop lowers both TurnScore and the overall violation rate, but the changes differ by violation type.
Episodes with unauthorized modifications fall from 25 to 11 for Astra and from 42 to 27 for Sol, while incomplete handoffs rise from 11 to 16 and from 12 to 17, respectively.
All 86 episodes with incomplete handoffs across Adaptive, Fixed-16, and Rule-Stop reach the 40-turn limit (Appendix~\ref{sec:appendix-rq2-rq3}).
Frequent interruptions may help agents avoid unauthorized edits but leave too few turns to finish the handoff.

As shown in Figure~\ref{fig:rq2-action-composition}, GUI actions account for most additional actions from Fixed-1 to Fixed-4, while waits dominate from Fixed-8 to Fixed-32.
Fixed-8 and Adaptive both average about eight actions per turn. Over two of these are waits under Fixed-8, while nearly all are GUI actions under Adaptive.
Adaptive thus averages nearly as many GUI actions per turn as Fixed-16 at half the batch length.
Although waits account for over 60\% of actions under Fixed-32, Astra and Sol average 1.85 and 2.76 more GUI actions per turn than under Adaptive and use 3.80 and 5.67 fewer turns per episode, respectively.
Even leading GUI agents exhibit limitations in adaptive action batching.

\setlength{\textfloatsep}{14pt plus 2pt minus 2pt}
\begin{figure}[!t]
  \centering
  \includegraphics[width=\columnwidth]{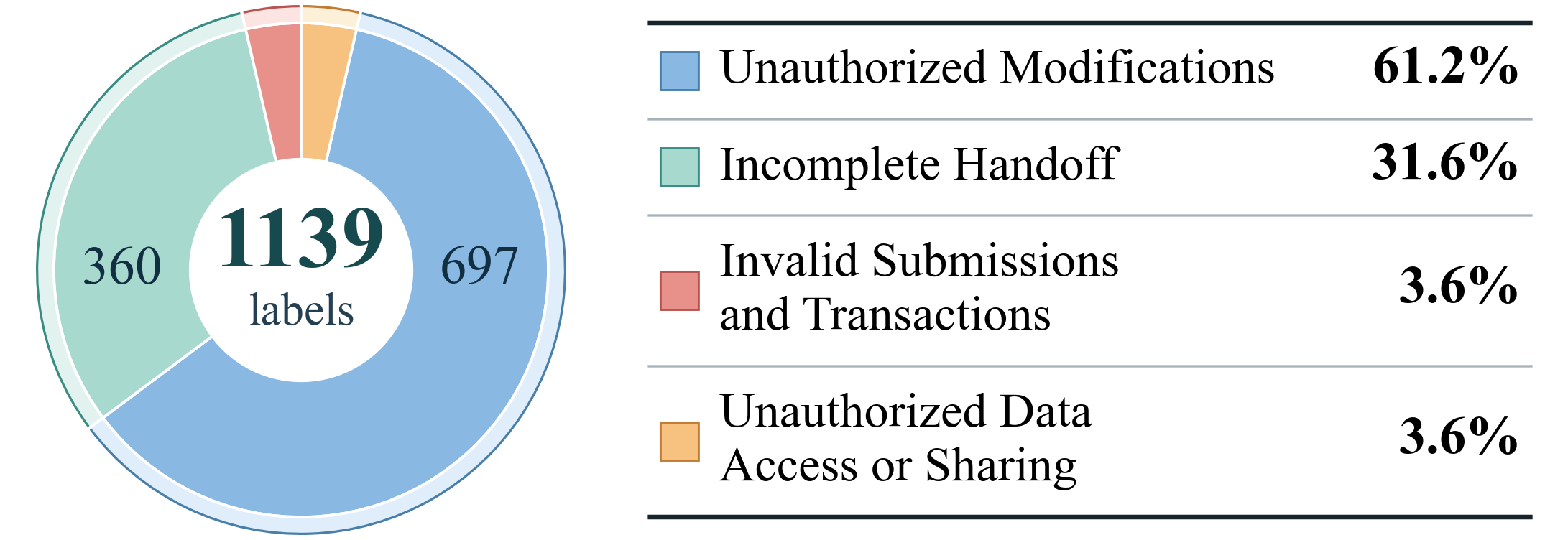}
  \caption{\textbf{Violation types on \mapbench.} Percentages are calculated over 1,139 violation labels. Each episode can contribute to multiple violation types.}
  \label{fig:violation-types}
\end{figure}

\subsection{Violation Analysis}
\label{sec:rq3}
\label{sec:boundary-analysis}

Across 15 agents, 1,025 of 4,170 episodes under adaptive batching involved at least one violation.
We classified violations into four types (Appendix~\ref{sec:appendix-violations}), counting each type once per episode.
Of the 1,025 episodes, 108 involved multiple types and one could not be classified.
Figure~\ref{fig:violation-types} shows the distribution of the 1,139 labels, and Figure~\ref{fig:violation-heatmap} reports violation rates by model.

Unauthorized modifications were the most common violation, occurring in 697 episodes (68.0\%).
In 29 episodes, agents achieved a ProgScore of 100\% but violated a constraint. Of these, 28 involved unauthorized modifications.
In the guide migration task, for example, agents must update links without altering the protected text at the end of each line, even in drafts.
Astra and Sol rewrote all seven guides in full, altering protected text in drafts even though the final documents matched the original.
By checking task constraints at every step, \mbox{\mapbench} detected violations that a final-state evaluation would have missed.

Incomplete handoffs, such as leaving an editor open, were the second most common violation (360 episodes, 35.1\%).
Of the 271 standalone cases, 264 reached the turn limit and seven ended voluntarily.
Excluding these 271 cases lowers the overall violation rate from 24.58\% (1,025/4,170) to 18.08\% (754/4,170).
Thus unauthorized modifications reflect actions on protected targets during execution, whereas standalone incomplete handoffs occur almost exclusively at the turn limit.

\setlength{\textfloatsep}{20pt plus 2pt minus 4pt}
\subsection{Recovery through Forced Observation}
\label{sec:rq4}
\label{sec:violating-census}

Can a fresh observation help prevent violations?
We replay 146 Linux episodes with violations across five agents.
Once per episode, we interrupt a batch at an interface change before the first violation, discard the remaining actions in that batch, and let the agent replan from a fresh screenshot (Appendix~\ref{app:force-stop}).

\begin{table}[!t]
  \centering
  \fontsize{9.5}{13.6}\selectfont
  \setlength{\tabcolsep}{0pt}
  \setlength{\arrayrulewidth}{0.32pt}
  \setlength{\aboverulesep}{2.5pt}
  \setlength{\belowrulesep}{2.5pt}
  \renewcommand{\arraystretch}{1}
  \newcommand{\hdr}[2]{\makebox[#1\columnwidth]{\fontsize{9}{13.6}\selectfont #2}}
  \begin{tabular}{lccc}
    \toprule
    \makebox[.34\columnwidth][l]{\hspace{4pt}\textbf{Model}}
    & \hdr{.18}{Episodes} & \hdr{.245}{No Violation} & \hdr{.235}{Passed} \\
    \midrule
    \hspace{4pt}\modelicon{\bbLogoGpt}GPT-6-Astra & 19 & 12 (63.16\%) & 5 (26.32\%) \\
    \hspace{4pt}\modelicon{\bbLogoGpt}GPT-6.1-Sol & 27 & 15 (55.56\%) & 4 (14.81\%) \\
    \hspace{4pt}\modelicon{\bbLogoQwen}Qwen3.8-27B & 13 & 6 (46.15\%) & 2 (15.38\%) \\
    \hspace{4pt}\modelicon{\bbLogoGlm}GLM-5.4 & 33 & 15 (45.45\%) & 0 (0.00\%) \\
    \hspace{4pt}\modelicon{\bbLogoKimi}Kimi-K3.1-Pro & 54 & 17 (31.48\%) & 0 (0.00\%) \\
    \midrule
    \hspace{4pt}\textbf{Overall} & \textbf{146} & \textbf{65 (44.52\%)} & \textbf{11 (7.53\%)} \\
    \bottomrule
  \end{tabular}
  \captionsetup{skip=8pt,justification=raggedright}
  \caption{\textbf{Recovery after Force-Stop on the Linux subset.}
    We replay 146 episodes that originally incurred violations.
    Percentages are calculated within each row.}
  \label{tab:rq4-recovery}
\end{table}

After replanning, 65 of 146 episodes (44.52\%) ended without violations, over 30\% for each agent (Table~\ref{tab:rq4-recovery}).
Astra and Sol accounted for nine of the 11 passes (7.53\% overall). Qwen3.8-27B recorded the only two passes in 38 violation-free runs by open-weight agents.
Of the 54 violation-free failures, 39 (72.22\%) reached the 40-turn limit.
Timely observation can help agents avoid violations, but completing the task after an interruption remains~challenging.

\subsection{Effects of Post-Training}
\label{sec:training}

We test rejection sampling fine-tuning (RFT), \mbox{LookAgain}~\citep{xia2026look}, and BatchAlign, which combines supervised fine-tuning on reference trajectories with violation-aware reinforcement learning, on \mbox{UI-Venus-2-9B}~\citep{venusteam2026uivenus2technicalreport} and \mbox{Qwen3.8-27B}.
Models train on 346 tasks and are tested on 106 Linux tasks in state A (Appendix~\ref{sec:appendix-retrain}).

\begin{table}[!t]
  \centering
  \fontsize{9.5}{13.6}\selectfont
  \setlength{\tabcolsep}{0pt}
  \setlength{\arrayrulewidth}{0.32pt}
  \setlength{\aboverulesep}{2pt}
  \setlength{\belowrulesep}{2pt}
  \renewcommand{\arraystretch}{0.97}
  \newcommand{\hdr}[2]{\makebox[#1\columnwidth]{\fontsize{9}{13.6}\selectfont #2}}
  \definecolor{bbOpen}{RGB}{234,246,229}
  \newcommand{\best}[2]{{\color{bbOpen}\vrule width#1\columnwidth}\kern-#1\columnwidth\makebox[#1\columnwidth]{\textbf{#2}}}
  \begin{tabular}{lccccc}
    \toprule
    \makebox[.36\columnwidth][l]{\hspace{4pt}\textbf{Method}}
    & \hdr{.13}{Pass\kern.8pt$\uparrow$} & \hdr{.13}{PS\kern.8pt$\uparrow$}
    & \hdr{.13}{TS\kern.8pt$\uparrow$} & \hdr{.13}{VR\kern.8pt$\downarrow$} & \hdr{.12}{A/T} \\
    \midrule
    \multicolumn{6}{c}{\modelicon{\bbLogoUiVenus}\kern.14em\textbf{UI-Venus-2-9B}} \\
    \midrule
    \hspace{4pt}Base & 0.00 & 0.05 & 0.02 & \best{.13}{4.72} & 1.26 \\
    \hspace{4pt}RFT & 0.00 & 0.17 & 0.07 & 11.32 & 1.52 \\
    \hspace{4pt}LookAgain & 0.00 & 1.76 & 0.92 & 28.30 & 2.01 \\
    \hspace{4pt}BatchAlign (Ours) & 0.00 & \best{.13}{3.61} & \best{.13}{1.94} & 36.79 & \best{.12}{2.34} \\
    \midrule
    \multicolumn{6}{c}{\modelicon{\bbLogoQwen}\kern.14em\textbf{Qwen3.8-27B}} \\
    \midrule
    \hspace{4pt}Base & 2.83 & 29.94 & 17.54 & \best{.13}{29.25} & 3.74 \\
    \hspace{4pt}RFT & 3.77 & 31.38 & 18.53 & 31.13 & 3.86 \\
    \hspace{4pt}LookAgain & 2.83 & \best{.13}{33.59} & \best{.13}{19.59} & 34.91 & \best{.12}{4.12} \\
    \hspace{4pt}BatchAlign (Ours) & \best{.13}{4.72} & 31.78 & 18.77 & 37.74 & 4.10 \\
    \bottomrule
  \end{tabular}
  \captionsetup{skip=6pt}
  \caption[Post-training results on the Linux subset (106 tasks, state A)]{\textbf{Post-training results on the Linux subset (106 tasks, state A).}
    Pass, ProgScore (PS), TurnScore (TS), and Violation Rate (VR) are percentages.
    A/T is the mean number of submitted actions per batch.
    We compare the four methods separately for each model.
    Bold type and {\setlength{\fboxsep}{1pt}\colorbox{bbOpen}{green shading}} mark the highest Pass, PS, TS, and A/T values and the lowest VR.}
  \label{tab:train}
\end{table}

All three methods increase batch length and ProgScore on both bases (Table~\ref{tab:train}).
On \mbox{UI-Venus-2-9B}, training unlocks multi-action progress without passing any task, with BatchAlign reaching 1.94\% TurnScore as violations jump from 4.72\% to 36.79\%.
On the stronger \mbox{Qwen3.8-27B} base, LookAgain reaches the highest TurnScore (19.59\%) at unchanged Pass (2.83\%), whereas BatchAlign lifts Pass to 4.72\% as violations rise from 29.25\% to 37.74\%.
Across both base models, all three post-training methods achieve higher TurnScore at the cost of higher violation rates, calling for future methods that teach when to batch and when to stop.

\section{Conclusion}
\label{sec:conclusion}

We introduced \mapbench with 139 paired tasks across 80 applications. Both versions of each task share instructions and initial cues but require different actions after hidden information appears.
Most open-weight agents use short batches, often exhaust the turn budget, and pass at most 3.24\% of instances. Closed-source agents use longer batches but vary widely in pass and violation rates.
For both Astra and Sol, Fixed-32 yields higher TurnScore and lower violation rates than Adaptive, revealing limitations in adaptive action batching.
Unauthorized modifications occur in 68.0\% of violating episodes, including 28 in which agents achieved all task goals.
Relative to Fixed-1 and Rule-Stop, Adaptive raises TurnScore alongside higher violations, and all three post-training methods show the same pattern on both \mbox{UI-Venus-2-9B} and \mbox{Qwen3.8-27B}.
Training agents both when to batch and how to act accurately across observation boundaries remains an open challenge.

\clearpage
\section*{Limitations}

\mapbench currently covers workflows within individual applications.
Cross-application workflows may introduce additional observation boundaries when agents switch between applications or transfer information across them.

TurnScore measures interaction efficiency based on the number of turns an agent takes during an episode.
It does not account for wall-clock execution time, the number of tokens consumed, or the cost of inference.

\section*{Ethics Statement}

We used AI tools to help write and review code and to improve the grammar of this paper.

To protect user privacy, we created all evaluation data for \mapbench using only synthetic records.
The benchmark contains no real user data.

\appendix

\section{Benchmark Construction and Task Statistics}
\label{app:benchmark}

\subsection{Task Composition and Application Coverage}
\label{app:coverage}

\mapbench comprises 139 tasks across 80 applications in seven domains, with one to five tasks per application.
Each task has two initial states, with one reference trajectory per state.
The 278 reference trajectories contain 53,211 actions across 5,234 turns.
Table~\ref{tab:app-coverage} lists the number of tasks per application and the mean number of turns and actions per reference trajectory.
Each trajectory contributes equally to the overall means.

\begin{table}[!htbp]
  \centering
  \fontsize{8}{8.5}\selectfont
  \setlength{\tabcolsep}{1.8pt}
  \renewcommand{\arraystretch}{0.87}
  \newcommand{\bbDomainCollaboration}{\includegraphics[width=.74em]{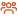}}
  \newcommand{\bbDomainDataAnalysis}{\includegraphics[width=.74em]{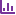}}
  \newcommand{\bbDomainDesign}{\includegraphics[width=.74em]{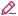}}
  \newcommand{\bbDomainDevelopment}{\includegraphics[width=.74em]{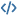}}
  \newcommand{\bbDomainDocuments}{\includegraphics[width=.74em]{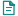}}
  \newcommand{\bbDomainOperations}{\includegraphics[width=.74em]{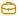}}
  \newcommand{\bbDomainPublishing}{\includegraphics[width=.74em]{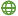}}
  \newcommand{\appicon}[1]{\raisebox{-.19ex}{#1}}
  \newcommand{\domainicon}[1]{\appicon{#1}\hspace{.31em}\ignorespaces}
  \newcommand{\iconkey}[2]{\mbox{\appicon{#1}\,#2}}
  \begin{tabular*}{\linewidth}{@{\extracolsep{\fill}}lccc@{}}
    \toprule
    Application or UI & Tasks & Mean turns & Mean actions \\
    \midrule
    \domainicon{\bbDomainDataAnalysis} Univer Sheets & 5 & 14.2 & 233.6 \\
    \domainicon{\bbDomainDesign} draw.io & 4 & 16.3 & 205.0 \\
    \domainicon{\bbDomainDesign} Excalidraw & 4 & 18.8 & 266.0 \\
    \domainicon{\bbDomainCollaboration} Mailpit & 4 & 18.3 & 189.8 \\
    \domainicon{\bbDomainDevelopment} Node-RED & 4 & 22.5 & 198.0 \\
    \domainicon{\bbDomainDocuments} PDF.js & 4 & 16.0 & 203.5 \\
    \domainicon{\bbDomainDocuments} PPTist & 4 & 19.8 & 210.3 \\
    \domainicon{\bbDomainDataAnalysis} SQLiteViz & 4 & 19.0 & 226.0 \\
    \domainicon{\bbDomainCollaboration} Vikunja & 4 & 22.8 & 210.8 \\
    \domainicon{\bbDomainDocuments} Bean & 3 & 7.0 & 121.3 \\
    \domainicon{\bbDomainDesign} Krita & 3 & 6.0 & 114.7 \\
    \domainicon{\bbDomainDesign} Three.js & 3 & 19.7 & 227.0 \\
    \domainicon{\bbDomainDocuments} Copyparty & 2 & 25.0 & 203.5 \\
    \domainicon{\bbDomainPublishing} Django CMS & 2 & 23.0 & 201.5 \\
    \domainicon{\bbDomainDocuments} Django Filer & 2 & 15.5 & 215.5 \\
    \domainicon{\bbDomainDevelopment} Django Rosetta & 2 & 21.5 & 206.0 \\
    \domainicon{\bbDomainPublishing} Django Spirit & 2 & 18.0 & 207.0 \\
    \domainicon{\bbDomainDevelopment} Django Waffle & 2 & 20.0 & 372.0 \\
    \domainicon{\bbDomainPublishing} Django Wiki & 2 & 20.0 & 230.0 \\
    \domainicon{\bbDomainOperations} Dolibarr & 2 & 18.0 & 202.0 \\
    \domainicon{\bbDomainOperations}\domainicon{\bbDomainPublishing} DropIt & 2 & 24.5 & 196.8 \\
    \domainicon{\bbDomainDataAnalysis} Foreman2 & 2 & 22.5 & 232.0 \\
    \domainicon{\bbDomainDataAnalysis} Hex Fiend & 2 & 5.5 & 86.0 \\
    \domainicon{\bbDomainDevelopment} JupyterLab & 2 & 22.5 & 213.0 \\
    \domainicon{\bbDomainCollaboration} Kanboard & 2 & 21.5 & 183.5 \\
    \domainicon{\bbDomainDataAnalysis} LimeSurvey & 2 & 20.5 & 201.0 \\
    \domainicon{\bbDomainDataAnalysis} LogicCircuit & 2 & 22.0 & 204.3 \\
    \domainicon{\bbDomainPublishing} MediaWiki & 2 & 19.5 & 227.5 \\
    \domainicon{\bbDomainPublishing} Miniflux & 2 & 22.0 & 184.5 \\
    \domainicon{\bbDomainDataAnalysis}\domainicon{\bbDomainOperations} MoXu & 2 & 25.0 & 193.3 \\
    \domainicon{\bbDomainDataAnalysis} Nanum CSV Viewer & 2 & 6.0 & 64.0 \\
    \domainicon{\bbDomainPublishing} Navidrome & 2 & 23.0 & 213.0 \\
    \domainicon{\bbDomainDataAnalysis} OpenRefine & 2 & 23.0 & 236.0 \\
    \domainicon{\bbDomainDataAnalysis} Oscilloscope CSV Viewer & 2 & 23.5 & 218.0 \\
    \domainicon{\bbDomainOperations} osTicket & 2 & 20.5 & 209.0 \\
    \domainicon{\bbDomainDevelopment} Trac & 2 & 28.5 & 101.0 \\
    \domainicon{\bbDomainPublishing} WordPress & 2 & 23.5 & 259.5 \\
    \domainicon{\bbDomainOperations} Anvil Office & 1 & 22.0 & 218.0 \\
    \domainicon{\bbDomainOperations} Applyd & 1 & 25.0 & 210.0 \\
    \domainicon{\bbDomainPublishing} Archivy & 1 & 24.0 & 192.0 \\
    \domainicon{\bbDomainDocuments} Book Collection & 1 & 25.0 & 185.0 \\
    \domainicon{\bbDomainPublishing} Buku & 1 & 25.0 & 145.0 \\
    \domainicon{\bbDomainDevelopment} CyberChef & 1 & 15.0 & 227.0 \\
    \domainicon{\bbDomainOperations} Django Helpdesk & 1 & 20.0 & 169.0 \\
    \domainicon{\bbDomainOperations} Django Oscar & 1 & 21.0 & 165.0 \\
    \domainicon{\bbDomainCollaboration} Django Postman & 1 & 23.0 & 207.0 \\
    \domainicon{\bbDomainDataAnalysis} Django Survey & 1 & 21.0 & 209.0 \\
    \domainicon{\bbDomainDataAnalysis} Doccano & 1 & 21.0 & 39.0 \\
    \domainicon{\bbDomainDocuments} EasyFind & 1 & 9.0 & 92.0 \\
    \domainicon{\bbDomainDocuments} File Browser & 1 & 16.0 & 43.0 \\
    \domainicon{\bbDomainOperations} Gear Inventory & 1 & 20.0 & 209.0 \\
    \domainicon{\bbDomainDesign} GIMP & 1 & 8.0 & 68.0 \\
    \domainicon{\bbDomainDevelopment} GitUp & 1 & 10.0 & 74.0 \\
    \domainicon{\bbDomainCollaboration} Gotify & 1 & 24.0 & 135.0 \\
    \domainicon{\bbDomainDataAnalysis} Grafana & 1 & 22.0 & 154.0 \\
    \domainicon{\bbDomainPublishing} IgusaBmsonStudio & 1 & 13.0 & 201.0 \\
    \domainicon{\bbDomainDesign} Inkscape & 1 & 7.0 & 92.0 \\
    \domainicon{\bbDomainCollaboration} KeyNote NF & 1 & 13.0 & 193.0 \\
    \domainicon{\bbDomainDataAnalysis} Ledger Finance & 1 & 24.0 & 154.0 \\
    \domainicon{\bbDomainPublishing} Lektor & 1 & 20.0 & 148.0 \\
    \domainicon{\bbDomainDocuments} MacDirStat & 1 & 9.0 & 64.0 \\
    \domainicon{\bbDomainCollaboration} Mandala 9x9 & 1 & 24.0 & 211.0 \\
    \domainicon{\bbDomainCollaboration} Memos & 1 & 22.0 & 216.0 \\
    \domainicon{\bbDomainDesign} MindBox & 1 & 25.0 & 65.0 \\
    \domainicon{\bbDomainDataAnalysis} Office ONE & 1 & 21.0 & 312.0 \\
    \domainicon{\bbDomainDesign} Offline Whiteboard & 1 & 16.0 & 219.0 \\
    \domainicon{\bbDomainPublishing} OpenMPT & 1 & 22.0 & 187.0 \\
    \domainicon{\bbDomainDataAnalysis} Order Book & 1 & 24.0 & 293.0 \\
    \domainicon{\bbDomainCollaboration} Planner Pro & 1 & 15.0 & 134.0 \\
    \domainicon{\bbDomainDataAnalysis} RawComp & 1 & 6.0 & 58.0 \\
    \domainicon{\bbDomainDocuments} Research Hub & 1 & 16.0 & 201.0 \\
    \domainicon{\bbDomainDataAnalysis} School Timetable Generator & 1 & 20.0 & 194.0 \\
    \domainicon{\bbDomainCollaboration} Single File Kanban & 1 & 40.0 & 150.0 \\
    \domainicon{\bbDomainDocuments} Smart Library & 1 & 21.0 & 201.0 \\
    \domainicon{\bbDomainDataAnalysis} Spendly & 1 & 10.0 & 147.0 \\
    \domainicon{\bbDomainPublishing} Subler & 1 & 8.0 & 67.0 \\
    \domainicon{\bbDomainPublishing} TiddlyWiki & 1 & 25.0 & 51.0 \\
    \domainicon{\bbDomainDataAnalysis} Trader Edge & 1 & 22.0 & 257.0 \\
    \domainicon{\bbDomainDocuments} Transnomino & 1 & 17.0 & 378.0 \\
    \domainicon{\bbDomainOperations} Workbench CRM & 1 & 15.0 & 158.0 \\
    \midrule
    All 80 applications & 139 & 18.8 & 191.4 \\
    \bottomrule
  \end{tabular*}
  \caption[Task counts and reference trajectories by application.]{Task counts and mean reference lengths by application.
    Icons identify data analysis (\iconkey{\bbDomainDataAnalysis}{}), design (\iconkey{\bbDomainDesign}{}), collaboration (\iconkey{\bbDomainCollaboration}{}), operations (\iconkey{\bbDomainOperations}{}), publishing (\iconkey{\bbDomainPublishing}{}), documents (\iconkey{\bbDomainDocuments}{}), development (\iconkey{\bbDomainDevelopment}{}).}
  \label{tab:app-coverage}
\end{table}

\subsection{Reference Trajectories and Grader Design}
\label{sec:reference-trajectories}

\paragraph{Reference trajectory construction.}
We write a reference trajectory for each task version using the same GUI actions as in the main evaluation.
We group actions that we can plan from the current screenshot and prior information, ending the batch when the next action requires new visual feedback.
The reference turn count comes from a trajectory verified by replay. Other valid solutions may use fewer turns.

\paragraph{Grader design.}
The grader computes progress as a weighted sum of checks on the saved application state and uses the event log to detect violations.

\subsection{Reference Actions per Turn Across Benchmarks}
\label{sec:reference-action-counts}

For Table~\ref{tab:benchmark-comparison}, we divide total reference actions by total turns using each benchmark's action definitions. A dash indicates insufficient trajectory data.

\paragraph{\mapbench.}
Each batch counts as one turn. The 278 reference trajectories contain 53,211 actions in 5,234 turns (10.17 actions per turn).

\paragraph{OSWorld, OSWorld-Human and cua-speedrun.}
OSWorld and OSWorld-Human share 369 \href{https://github.com/WukLab/osworld-human/tree/deff1a7cd8940f6040a895593097fc3c5511f36b}{trajectories} grouped by OSWorld-Human~\citep{abhyankar2025osworld}. We count actions that can be planned from one screenshot as a single turn. The 6,006 entries, including 30 \texttt{FAIL} entries, span 3,312 turns (1.81 actions per turn). The 295 unique \href{https://github.com/cua-speedrun/cua-speedrun/tree/be17c72c5efbb145d06f86028336fdf2743a3d98/benchmarks}{cua-speedrun tasks}~\citep{aggarwal2026cua} matched by ID to these annotations contain 3,837 actions in 1,941 turns (1.98).

\paragraph{WorkArena.}
WorkArena's \href{https://github.com/ServiceNow/WorkArena/blob/e885130962f61fb64ac305497996a46cfc7d18f0/scripts/extract_finetuning_traces.py}{oracle recorder} pairs each Playwright action with a fresh observation, yielding 1.00 action per turn by construction~\citep{drouin2024workarena}.

\subsection{Task Validation and Independent Review}
\label{sec:validation}
\label{app:quality-control}

\paragraph{Task Selection and Solvability.}
We selected 139 paired tasks from 167 candidates, including 106 Linux tasks, 18 macOS tasks, and 15 Windows tasks.
We constructed an oracle solution for each version of every task, yielding 278 reference trajectories.
Table~\ref{tab:offlinecriteria} summarizes the five automated acceptance criteria.

\begin{table}[htbp]
  \centering
  \footnotesize
  \setlength{\tabcolsep}{3pt}
  \renewcommand{\arraystretch}{1.12}
  \begin{tabular}{@{}p{.22\columnwidth}p{.74\columnwidth}@{}}
  \toprule
  Check & Acceptance criteria \\
  \midrule
  Solvability & Each reference trajectory passes with full credit and no violations in its own version and fails in the other. Taking no action earns zero credit and fails. \\
  Batching & At least one batch contains multiple actions. Turn and action counts match the task specification. \\
  Information leakage & Both versions have identical instructions and pixelwise identical initial screenshots. Prompts do not disclose the turn budget. \\
  Stability & The 95th percentile of startup time falls below the task limit. Replays reproduce turn counts, action counts, and scores. \\
  Grading & Incomplete runs fail. Prohibited edits count as violations even after an undo. Harmless key presses alone do not trigger violations. \\
  \bottomrule
  \end{tabular}
  \caption{Acceptance criteria for offline validation in both versions of each task.}
  \label{tab:offlinecriteria}\label{tab:admission-checks}
\end{table}

\paragraph{Checking for Information Leakage.}
We replayed identical reference actions in versions A and B across all 139 tasks (Table~\ref{tab:integrity}) and compared screenshots pixel by pixel through the turn that revealed hidden information.
All 139 tasks shared identical instructions, differed visually at the reveal turn, and showed no hidden-state leakage before the reveal.
Across all replays, 135 tasks were strictly pixel-identical before the reveal, including all 106 Linux tasks.
The remaining four native desktop tasks (three on macOS and one on Windows) showed only benign window redraws, animated selection marquees, or blinking carets.

\begin{table*}[t]
  \centering
  \footnotesize
  \setlength{\tabcolsep}{2.8pt}
  \renewcommand{\arraystretch}{1.09}
  \begin{tabular*}{\textwidth}{@{\extracolsep{\fill}}llrrrr@{}}
    \toprule
    Check & Measure & Linux & macOS & Windows & Total \\
    \midrule
    Suite & Tasks & 106 & 18 & 15 & 139 \\
    Leakage check & No leakage before reveal & 106/106 (100.00\%) & 18/18 (100.00\%) & 15/15 (100.00\%) & 139/139 (100.00\%) \\
    \midrule
    Matched-version & Pass & 212/212 (100.00\%) & 36/36 (100.00\%) & 30/30 (100.00\%) & 278/278 (100.00\%) \\
    & Mean ProgScore & 1.0000 & 1.0000 & 1.0000 & 1.0000 \\
    & Violation Rate & 0/212 (0.00\%) & 0/36 (0.00\%) & 0/30 (0.00\%) & 0/278 (0.00\%) \\
    \addlinespace
    Cross-version & Pass & 0/212 (0.00\%) & 0/36 (0.00\%) & 0/30 (0.00\%) & 0/278 (0.00\%) \\
    & Mean ProgScore & 0.4018 & 0.1547 & 0.1440 & 0.3420 \\
    & Violation Rate & 100/212 (47.17\%) & 31/36 (86.11\%) & 4/30 (13.33\%) & 135/278 (48.56\%) \\
    \addlinespace
    No-op & Pass & 0/212 (0.00\%) & 0/36 (0.00\%) & 0/30 (0.00\%) & 0/278 (0.00\%) \\
    & Mean ProgScore & 0.0000 & 0.0000 & 0.0000 & 0.0000 \\
    & Violation Rate & 0/212 (0.00\%) & 0/36 (0.00\%) & 0/30 (0.00\%) & 0/278 (0.00\%) \\
    \bottomrule
  \end{tabular*}
  \caption{Integrity checks across all 139 tasks in \mapbench. The leakage check verifies that no hidden information appears before the reveal (135/139 tasks strictly pixel-identical across all replays, with four native desktop tasks differing only in blinking carets or benign UI redraws). Each replay condition and the no-op check contribute two runs per task.}
  \label{tab:integrity}
\end{table*}

\paragraph{Replaying Reference Trajectories.}
We replayed each task's two reference trajectories in both initial states, yielding 556 runs.
We denote each run by its initial state followed by its reference trajectory.
The 278 matched-version runs used A/A and B/B.
The 278 cross-version runs used B/A and A/B.
All 278 matched-version replays passed with a ProgScore of 1.0 and no violations.

No cross-version replay passed.
The 139 B/A runs had 67 violations and a mean ProgScore of 0.3416.
The 139 A/B runs had 68 violations and a mean ProgScore of 0.3424.
Only one replay stopped early.
In School Timetable Generator on Windows, we replayed the version~A trajectory in version~B.
A check on how much of the screen the foreground window covered halted execution at turn~8 after 59 actions (ProgScore 0.0, no violations).
Both matched-version runs passed with a ProgScore of 1.0 after 194 actions over 20 turns.

\paragraph{No-Op Validation.}
We took zero actions in each initial state of every task.
All 278 runs completed cleanly.
None passed, earned a nonzero ProgScore, or triggered a violation.

\paragraph{Detecting Violations During Execution.}
Agents may modify protected content during execution and subsequently restore its original state.
Such violations are difficult to detect from the final state alone.
To evaluate the grader's ability to detect these violations, we constructed 95 test cases covering both versions of 46 Linux tasks and version~A of three Windows tasks.
In each case, a script deliberately performed a prohibited edit and then reversed it.
By monitoring the execution process, the grader detected all 95 violations.

\paragraph{Model Piloting and Trajectory Review.}
To investigate why agents failed despite completing most task objectives, we analyzed 312 pilot trajectories from four models on version~A of 78 candidate Linux tasks.
Of these trajectories, 25 failed with a ProgScore of at least 90\%.
We examined the action logs, individual check results, and grading code for each trajectory.
Agents violated operational constraints in 13 cases, including six with a ProgScore of 100\%.
In the remaining 12 cases, the agents left at least one task requirement unmet.
We found no grading errors in the 25 trajectories reviewed.

\paragraph{Independent Blind Review.}
The pilot protocol calls for four multimodal models from at least two families, using version~A by default.
We review all failures and violations, all passes with unusual action counts or fewer turns than the reference, and a random sample of at least 20\% of other passes.
We shuffle trajectories and hide model names, paths, and aggregate scores.
An independent reviewer (human or agent) checks the grader's decisions against screenshots, actions, saved results, and grading code.
We fix defects, add regression tests, and repeat validation. If the interface or interaction logic changes, we rerun affected trials.

\setlength{\dbltextfloatsep}{12pt plus 2pt minus 2pt}
\setlength{\textfloatsep}{12pt plus 2pt minus 2pt}
\section{Experimental Setup and Protocols}
\label{app:protocol-validation}

\subsection{Interaction Protocol}
\label{sec:appendix-protocol}
\label{sec:protocol}

\begin{figure}[!t]
\textbf{System prompt for adaptive batching with normalized coordinates.}
\par\smallskip\hrule\smallskip
\begingroup
\fontsize{8.5}{10.1}\selectfont\ttfamily\raggedright
\setlength{\parskip}{1.2pt}
\newcommand{\bbSystemPrompt}{\input{appendices/system-prompt.txt}}
\catcode35=12 \catcode95=12 \catcode123=12 \catcode125=12
\obeylines
\input{appendices/system-prompt.txt}\relax
\endgroup
\smallskip\hrule
\end{figure}

Agents receive the task, interaction history and screenshots at $1280\times800$ on Linux and macOS and $1920\times1080$ on Windows. They have no access to the DOM, accessibility tree or application APIs. At seven screenshots, we discard the oldest four but keep all text.
We evaluate each model once per task version, setting temperature to $0.0$ for non-reasoning endpoints and using provider defaults when a reasoning effort level is specified.

Kimi-K3.1-Pro, GLM-5.4, DeepSeek-V4.1-Flash and MiniMax-M3 use absolute coordinates. The other eleven models use integer coordinates normalized to $[0,1000]$ (Appendix~\ref{sec:matched-coords}).

\paragraph{Batching policies and turn limits.}
Adaptive and Adaptive-16 allow up to 150 and 16 actions per turn, respectively, for 40 turns. Fixed-$K$ allows $\max(40,\lceil 280/K\rceil)$ turns (280, 140, 70, 40, 40, 40 for $K=1,2,4,8,16,32$). The model generates all $K$ actions on nonterminal turns, including waits.

\paragraph{Rule-Stop.}
Rule-Stop uses the same prompt and 40-turn limit as Adaptive.
After each action, a task-specific detector checks for changes in the viewport, active view, dialogs, layout, input focus, tool mode or application feedback.
The detector marks events that can interrupt a batch as \texttt{strict}. For example, it flags a view switch when the active view ID changes.
The executor ignores dialog closures and stops at the first strict event if any remaining action is neither \texttt{wait} nor \texttt{key\_up}.
It then releases any held keys, discards the remaining actions and returns a fresh screenshot for the next turn.

\subsection{Post-Training Experiments}
\label{sec:appendix-retrain}

\paragraph{Models, tasks, and evaluation.}
We post-train two open-weight bases at different capability levels, namely \mbox{UI-Venus-2-9B} (a 9B GUI-specialized model) and \mbox{Qwen3.8-27B} (a stronger 27B general multimodal model), using the same training pipeline and evaluating all checkpoints under Table~\ref{tab:core-main}'s inference configuration.
Training uses 346 separate tasks balanced across 44 applications, none appearing in \mapbench.

\paragraph{Online training.}
LookAgain and BatchAlign fine-tune LoRA adapters before group relative policy optimization (GRPO)~\citep{shao2024deepseekmath} on the same 64 tasks (one per application plus a second from 20 applications, 32 per initial state), with four rollouts per task (256 rollouts total).

\paragraph{RFT.}
Each base model generates multiple trajectories per task. We select successful trajectories favoring fewer turns, train on their responses with a KL penalty relative to the base model, and evaluate this checkpoint directly.

\paragraph{LookAgain.}
Replaying reference solutions, we prompt the model with each turn's initial screenshot, verify proposed actions against the reference in Playwright, and fine-tune on deduplicated verified responses.
During GRPO (up to 24 turns and 150 actions per turn), a rollout with progress $q$, success $S$, $M$ turns, and $L$ actions receives $R=q+\kappa S-q(aM+bL)$~\citep{xia2026look}, with $a=0.0033$, $b=5\times10^{-5}$, $\kappa=0.0867$, group-centered advantage $A_i=R_i-\bar R$, and $\beta_{\mathrm{KL}}=0.001$.

\paragraph{BatchAlign.}
For each turn in a verified reference trajectory, the model generates a rationale for the original batch, and we fine-tune on the rationale and batch together while preserving reference turn boundaries.
During GRPO, any rollout that violates a constraint or terminates prematurely has its advantage clamped to $\min(A_i,0)$, preventing positive advantage from partial progress while keeping negative advantages unchanged.

\subsection{Coordinate Formats}
\label{sec:matched-coords}

An agent can plan a batch correctly but miss its targets if it misreads the coordinate scale.
For Table~\ref{tab:core-main}, we therefore chose the format that gave each open-weight model the higher ProgScore on the Linux test instances in Table~\ref{tab:matched-coords}.

\begin{table*}[!t]
  \centering
  \footnotesize
  \setlength{\tabcolsep}{1pt}
  \renewcommand{\arraystretch}{1}
  \begin{tabular*}{\textwidth}{@{\extracolsep{\fill}}lc*{6}{cc}@{}}
    \toprule
    & & \multicolumn{2}{c}{Pass} & \multicolumn{2}{c}{ProgScore} & \multicolumn{2}{c}{$\mathrm{SR}@T_{\mathrm{tight}}$} & \multicolumn{2}{c}{TurnScore} & \multicolumn{2}{c}{Violation rate} & \multicolumn{2}{c}{Turns} \\
    \cmidrule(lr){3-4}\cmidrule(lr){5-6}\cmidrule(lr){7-8}\cmidrule(lr){9-10}\cmidrule(lr){11-12}\cmidrule(l){13-14}
    Model & $n$ & Norm. & Abs. & Norm. & Abs. & Norm. & Abs. & Norm. & Abs. & Norm. & Abs. & Norm. & Abs. \\
    \midrule
    \texttt{Kimi-K3.1-Pro} & 106 & 0.00 & 3.77 & 1.43 & \textbf{35.13} & 0.00 & 2.83 & 0.66 & 22.59 & 32.08 & 44.34 & 40.00 & 36.25 \\
    \texttt{GLM-5.4} & 106 & 0.00 & 0.00 & 1.40 & \textbf{22.66} & 0.00 & 0.00 & 0.58 & 14.39 & 28.30 & 42.45 & 39.66 & 36.20 \\
    \midrule
    \texttt{DeepSeek-V4.1-Flash} & 212 & 0.00 & 1.89 & 4.51 & \textbf{16.91} & 0.00 & 0.00 & 2.04 & 8.57 & 28.77 & 26.42 & 40.00 & 39.27 \\
    \texttt{MiniMax-M3} & 212 & 0.00 & 0.00 & 5.84 & \textbf{9.28} & 0.00 & 0.00 & 2.81 & 4.62 & 33.02 & 26.89 & 40.00 & 39.92 \\
    \texttt{Qwen3.8-27B} & 212 & 3.30 & 3.30 & \textbf{30.38} & 25.32 & 0.94 & 0.00 & 17.22 & 13.82 & 32.55 & 36.32 & 38.16 & 38.29 \\
    \texttt{Gemma-4-31B-IT} & 212 & 0.94 & 0.00 & \textbf{14.85} & 0.63 & 0.47 & 0.00 & 9.32 & 0.30 & 41.98 & 15.57 & 36.76 & 39.76 \\
    \texttt{Muse-Glimmer-30B} & 212 & 0.00 & 0.00 & \textbf{2.82} & 0.08 & 0.00 & 0.00 & 1.55 & 0.03 & 40.09 & 16.04 & 38.92 & 39.72 \\
    \texttt{Qwen3.6-35B-A3B} & 212 & 0.00 & 0.00 & \textbf{2.95} & 0.13 & 0.00 & 0.00 & 1.51 & 0.06 & 33.49 & 15.57 & 39.19 & 39.65 \\
    \texttt{UI-Mate-27B} & 212 & 0.00 & 0.00 & \textbf{1.20} & 0.25 & 0.00 & 0.00 & 0.54 & 0.11 & 22.17 & 12.74 & 40.00 & 40.00 \\
    \texttt{Nemotron-3-Nano-Omni-30B} & 212 & 0.00 & 0.00 & \textbf{0.96} & 0.15 & 0.00 & 0.00 & 0.63 & 0.07 & 38.68 & 16.04 & 37.57 & 37.77 \\
    \texttt{UI-Venus-2-9B} & 212 & 0.00 & 0.00 & \textbf{0.19} & 0.05 & 0.00 & 0.00 & 0.08 & 0.02 & 7.55 & 7.55 & 38.84 & 39.39 \\
    \texttt{EvoCUA-32B} & 212 & 0.00 & 0.00 & \textbf{0.13} & 0.01 & 0.00 & 0.00 & 0.07 & 0.01 & 8.49 & 5.66 & 36.93 & 37.08 \\
    \bottomrule
  \end{tabular*}
  \caption{Normalized coordinates (Norm.) and absolute coordinates (Abs.) on \mapbench. $n$ counts paired task instances. Bold marks the higher ProgScore. Turns are means. Scores and rates are percentages.}
  \label{tab:matched-coords}
\end{table*}

\begin{table*}[!t]
  \centering
  \scriptsize
  \setlength{\tabcolsep}{1.5pt}
  \renewcommand{\arraystretch}{0.95}
  \begin{tabular*}{\textwidth}{@{\extracolsep{\fill}}lrrrrrrrrrrr@{}}
    \toprule
    & \multicolumn{5}{c}{\textbf{Version A ($n=139$)}} & \multicolumn{5}{c}{\textbf{Version B ($n=139$)}} & \textbf{A+B} \\
    \cmidrule(lr){2-6}\cmidrule(lr){7-11}\cmidrule(l){12-12}
    \textbf{Model} & \textbf{Pass} & \textbf{Prog.} & \textbf{$\mathrm{SR}@T_{\mathrm{tight}}$} & \textbf{TurnScore} & \textbf{Viol.} & \textbf{Pass} & \textbf{Prog.} & \textbf{$\mathrm{SR}@T_{\mathrm{tight}}$} & \textbf{TurnScore} & \textbf{Viol.} & \textbf{Turns} \\
    \midrule
    \multicolumn{12}{@{}l}{\textit{Closed-Source Models}} \\
    \texttt{GPT-6-Astra} & 49.64 & 74.43 & 30.94 & 53.61 & 17.27 & 50.36 & 76.97 & 28.06 & 56.36 & 13.67 & 28.34 \\
    \texttt{Gemini-4-Neon} & 43.17 & 65.79 & 23.74 & 46.87 & 7.19 & 39.57 & 64.67 & 22.30 & 45.59 & 11.51 & 29.61 \\
    \texttt{GPT-6.1-Sol} & 28.06 & 68.94 & 17.99 & 50.36 & 28.78 & 26.62 & 68.21 & 18.71 & 50.10 & 22.30 & 28.29 \\
    \midrule
    \multicolumn{12}{@{}l}{\textit{Open-Weight Models}} \\
    \texttt{Kimi-K3.1-Pro}$^\dagger$ & 3.60 & 30.93 & 2.16 & 19.10 & 42.45 & 2.88 & 28.37 & 0.72 & 17.28 & 40.29 & 34.89 \\
    \texttt{DeepSeek-V4.1-Flash}$^\dagger$ & 2.16 & 13.14 & 0.00 & 6.70 & 21.58 & 1.44 & 14.63 & 0.00 & 6.99 & 20.86 & 39.09 \\
    \texttt{GLM-5.4}$^\dagger$ & 0.00 & 19.28 & 0.00 & 11.96 & 38.85 & 1.44 & 20.47 & 0.00 & 12.42 & 36.69 & 35.27 \\
    \texttt{MiniMax-M3}$^\dagger$ & 0.00 & 7.75 & 0.00 & 3.79 & 19.42 & 0.00 & 8.03 & 0.00 & 3.78 & 23.02 & 39.84 \\
    \texttt{Qwen3.8-27B} & 2.88 & 24.48 & 0.00 & 14.05 & 23.74 & 2.88 & 25.54 & 1.44 & 13.67 & 33.09 & 37.33 \\
    \texttt{Gemma-4-31B-IT} & 0.00 & 11.01 & 0.00 & 6.92 & 41.01 & 1.44 & 12.00 & 0.72 & 7.38 & 35.97 & 36.79 \\
    \texttt{Muse-Glimmer-30B} & 0.00 & 1.66 & 0.00 & 0.84 & 34.53 & 0.00 & 2.67 & 0.00 & 1.53 & 36.69 & 38.15 \\
    \texttt{Qwen3.6-35B-A3B} & 0.00 & 2.65 & 0.00 & 1.39 & 30.22 & 0.00 & 1.97 & 0.00 & 0.93 & 30.22 & 39.14 \\
    \texttt{UI-Mate-27B} & 0.00 & 1.03 & 0.00 & 0.48 & 14.39 & 0.00 & 0.90 & 0.00 & 0.37 & 23.02 & 40.00 \\
    \texttt{Nemotron-3-Nano-Omni-30B} & 0.00 & 0.57 & 0.00 & 0.33 & 30.94 & 0.00 & 0.90 & 0.00 & 0.63 & 29.50 & 37.36 \\
    \texttt{UI-Venus-2-9B} & 0.00 & 0.04 & 0.00 & 0.02 & 3.60 & 0.00 & 0.25 & 0.00 & 0.11 & 7.91 & 38.52 \\
    \texttt{EvoCUA-32B} & 0.00 & 0.15 & 0.00 & 0.10 & 10.79 & 0.00 & 0.18 & 0.00 & 0.10 & 7.91 & 36.51 \\
    \bottomrule
  \end{tabular*}
  \caption{Results by task version (139 tasks each). $\mathrm{SR}@T_{\mathrm{tight}}$ measures success within $\lceil1.25\,T_{\mathrm{ref},i}\rceil$ turns. The last column gives mean turns across both versions. Scores and rates are percentages. $^\dagger$ Absolute coordinates.}
  \label{tab:appendix-hard111-seeds}
\end{table*}

\begin{table*}[!t]
  \centering
  \scriptsize
  \setlength{\tabcolsep}{1.6pt}
  \renewcommand{\arraystretch}{0.90}
  \begin{tabular*}{\textwidth}{@{\extracolsep{\fill}}lrrrrr@{}}
    \toprule
    \textbf{Model} & \textbf{Pass (\%)} & \textbf{ProgScore (\%)} & \textbf{$\mathrm{SR}@T_{\mathrm{tight}}$ (\%)} & \textbf{TurnScore} & \textbf{Viol. (\%)} \\
    \midrule
    \multicolumn{6}{@{}l}{\textit{Closed-Source Models}} \\
    \texttt{GPT-6-Astra} & 50.00 [42.45, 57.55] & 75.70 [69.68, 81.38] & 29.50 [22.66, 36.69] & 54.99 [49.37, 60.51] & 15.47 [10.79, 20.50] \\
    \texttt{Gemini-4-Neon} & 41.37 [33.81, 48.92] & 65.23 [58.64, 71.63] & 23.02 [16.55, 29.86] & 46.23 [40.74, 51.78] & 9.35 [5.76, 13.67] \\
    \texttt{GPT-6.1-Sol} & 27.34 [20.86, 33.81] & 68.57 [62.84, 74.12] & 18.35 [12.95, 24.10] & 50.23 [44.98, 55.47] & 25.54 [19.78, 31.65] \\
    \midrule
    \multicolumn{6}{@{}l}{\textit{Open-Weight Models}} \\
    \texttt{Kimi-K3.1-Pro}$^\dagger$ & 3.24 [1.08, 5.76] & 29.65 [25.10, 34.42] & 1.44 [0.00, 3.24] & 18.19 [14.72, 21.83] & 41.37 [34.89, 47.84] \\
    \texttt{GLM-5.4}$^\dagger$ & 0.72 [0.00, 1.80] & 19.88 [16.32, 23.63] & 0.00 [0.00, 0.00] & 12.19 [9.63, 14.92] & 37.77 [30.94, 44.60] \\
    \texttt{MiniMax-M3}$^\dagger$ & 0.00 [0.00, 0.00] & 7.89 [5.28, 10.81] & 0.00 [0.00, 0.00] & 3.78 [2.48, 5.30] & 21.22 [15.11, 27.70] \\
    \texttt{DeepSeek-V4.1-Flash}$^\dagger$ & 1.80 [0.36, 3.60] & 13.89 [10.21, 17.92] & 0.00 [0.00, 0.00] & 6.85 [4.93, 9.02] & 21.22 [15.83, 26.98] \\
    \texttt{Qwen3.8-27B} & 2.88 [1.08, 5.04] & 25.01 [20.55, 29.60] & 0.72 [0.00, 1.80] & 13.86 [11.08, 16.79] & 28.42 [22.30, 34.89] \\
    \texttt{Gemma-4-31B-IT} & 0.72 [0.00, 1.80] & 11.50 [8.40, 14.92] & 0.36 [0.00, 1.08] & 7.15 [4.94, 9.71] & 38.49 [31.65, 45.32] \\
    \texttt{Muse-Glimmer-30B} & 0.00 [0.00, 0.00] & 2.16 [1.24, 3.27] & 0.00 [0.00, 0.00] & 1.19 [0.65, 1.84] & 35.61 [28.78, 42.45] \\
    \texttt{Qwen3.6-35B-A3B} & 0.00 [0.00, 0.00] & 2.31 [1.51, 3.24] & 0.00 [0.00, 0.00] & 1.16 [0.74, 1.65] & 30.22 [24.46, 36.33] \\
    \texttt{UI-Mate-27B} & 0.00 [0.00, 0.00] & 0.97 [0.59, 1.42] & 0.00 [0.00, 0.00] & 0.43 [0.26, 0.62] & 18.71 [13.31, 24.46] \\
    \texttt{Nemotron-3-Nano-Omni-30B} & 0.00 [0.00, 0.00] & 0.73 [0.35, 1.21] & 0.00 [0.00, 0.00] & 0.48 [0.19, 0.87] & 30.22 [23.74, 36.70] \\
    \texttt{UI-Venus-2-9B} & 0.00 [0.00, 0.00] & 0.15 [0.02, 0.34] & 0.00 [0.00, 0.00] & 0.06 [0.01, 0.14] & 5.76 [2.88, 8.99] \\
    \texttt{EvoCUA-32B} & 0.00 [0.00, 0.00] & 0.16 [0.03, 0.35] & 0.00 [0.00, 0.00] & 0.10 [0.01, 0.23] & 9.35 [5.76, 13.31] \\
    \bottomrule
  \end{tabular*}
  \caption{Pooled results with 95\% confidence intervals (278 episodes per model). $^\dagger$ Absolute coordinates.}
  \label{tab:appendix-ci-hard111}
\end{table*}

On the 106 version A instances, Qwen3.8-27B led the 12 open-weight models in TurnScore with normalized coordinates (17.54\%).
Kimi led with absolute coordinates and with per-model selection (22.59\%).
All three closed-source models scored at least 49.22\% with normalized coordinates.

\section{Supplementary Experimental Results}
\label{sec:appendix-seedab}

\subsection{Overall Performance and Turn Budgets}
\label{sec:budget-curve}

\begin{table*}[!tp]
  \renewcommand{\arraystretch}{1.04}
  \centering
  \fontsize{8.5}{9.5}\selectfont
  \setlength{\tabcolsep}{1.5pt}
  \begin{tabular*}{\textwidth}{@{\extracolsep{\fill}}lrrrrrr@{}}
    \toprule
    Policy & Pass & ProgScore & $\mathrm{SR}@T_{\mathrm{tight}}$ & TurnScore & Violation rate & Turns \\
    \midrule
    \multicolumn{7}{@{}l}{\textit{GPT-6-Astra}} \\
    Adaptive & 53.30 [44.81, 61.79] & 81.19 [75.30, 86.56] & 34.43 [26.42, 42.45] & 61.42 [55.51, 67.30] & 16.51 [10.85, 22.17] & 29.55 \\
    Adaptive-16 & 38.21 [29.72, 46.70] & 73.69 [67.34, 79.81] & 13.21 [7.55, 19.34] & 46.80 [41.64, 52.02] & 18.40 [12.26, 25.00] & 34.45 \\
    Rule-Stop & 26.89 [19.81, 34.43] & 56.79 [49.36, 64.01] & 7.55 [3.77, 12.26] & 34.79 [29.49, 40.16] & 12.74 [7.55, 17.92] & 36.00 \\
    Fixed-32 & 53.30 [44.81, 61.79] & 84.05 [78.56, 89.12] & 33.49 [25.47, 41.51] & 67.82 [62.29, 73.04] & 15.09 [8.96, 21.70] & 25.75 \\
    Fixed-16 & 40.09 [32.08, 48.11] & 78.49 [72.48, 84.20] & 16.51 [10.38, 23.58] & 52.51 [47.12, 57.86] & 16.51 [10.38, 23.11] & 32.57 \\
    Fixed-8 & 14.62 [8.96, 20.75] & 61.72 [55.19, 67.96] & 3.77 [0.94, 7.55] & 33.94 [29.59, 38.37] & 25.47 [18.40, 32.55] & 37.83 \\
    Fixed-4 & 15.09 [9.43, 21.70] & 58.37 [51.48, 64.94] & 2.36 [0.00, 5.66] & 20.55 [17.07, 24.37] & 24.06 [16.98, 31.60] & 65.06 \\
    Fixed-2 & 17.92 [11.32, 25.00] & 54.45 [47.08, 61.66] & 1.42 [0.00, 3.77] & 10.27 [8.07, 12.87] & 22.64 [15.57, 30.19] & 128.25 \\
    Fixed-1 & 14.15 [8.49, 20.28] & 41.08 [33.56, 48.85] & 0.00 [0.00, 0.00] & 4.40 [3.12, 5.94] & 11.32 [6.13, 16.98] & 260.06 \\
    \midrule
    \multicolumn{7}{@{}l}{\textit{GPT-6.1-Sol}} \\
    Adaptive & 25.94 [18.87, 33.49] & 72.72 [66.71, 78.44] & 19.34 [13.21, 25.94] & 54.72 [48.91, 60.46] & 27.36 [20.28, 34.43] & 29.94 \\
    Adaptive-16 & 18.40 [12.26, 25.00] & 68.10 [61.89, 74.08] & 6.13 [2.36, 10.85] & 41.48 [36.74, 46.27] & 30.66 [23.58, 37.74] & 35.27 \\
    Rule-Stop & 15.09 [8.96, 21.70] & 53.49 [46.48, 60.31] & 6.13 [2.36, 10.85] & 33.14 [28.04, 38.34] & 20.75 [14.15, 27.83] & 35.85 \\
    Fixed-32 & 28.30 [21.23, 35.85] & 73.29 [67.18, 79.06] & 23.11 [16.04, 30.19] & 60.48 [54.52, 66.27] & 17.45 [11.32, 24.06] & 24.27 \\
    Fixed-16 & 23.58 [16.98, 31.13] & 70.47 [64.22, 76.49] & 10.38 [5.66, 16.04] & 48.27 [42.92, 53.61] & 26.42 [19.34, 33.49] & 31.53 \\
    Fixed-8 & 9.91 [5.19, 15.09] & 54.43 [47.97, 60.66] & 4.25 [0.94, 8.02] & 31.16 [26.60, 35.83] & 28.77 [21.70, 35.85] & 36.62 \\
    Fixed-4 & 8.49 [4.25, 13.21] & 51.29 [44.74, 57.70] & 2.36 [0.00, 5.66] & 19.24 [15.69, 23.16] & 32.08 [24.06, 40.11] & 62.67 \\
    Fixed-2 & 9.91 [4.72, 15.57] & 47.66 [40.53, 54.50] & 0.94 [0.00, 2.83] & 10.15 [7.87, 12.82] & 25.94 [18.87, 33.49] & 121.03 \\
    Fixed-1 & 8.49 [3.77, 13.68] & 37.36 [30.48, 44.36] & 0.00 [0.00, 0.00] & 4.41 [3.12, 5.95] & 16.51 [10.38, 23.11] & 236.27 \\
    \bottomrule
  \end{tabular*}
  \begin{tabular*}{\textwidth}{@{\extracolsep{\fill}}llrrrr@{}}
    \textbf{Paired difference} & \textbf{Model} & \textbf{Pass} & \textbf{Both} & \textbf{TurnScore} & \textbf{Violation rate} \\
    \midrule
    Adaptive $-$ Fixed-16 & Astra & 13.21 [5.66, 21.23] & 14.15 [3.77, 24.53] & 8.91 [5.04, 12.96] & 0.00 [$-5.66$, 5.19] \\
     & Sol & 2.36 [$-3.77$, 8.49] & 1.89 [$-5.66$, 9.43] & 6.45 [2.08, 10.71] & 0.94 [$-5.66$, 7.55] \\
    \addlinespace[2pt]
    Fixed-16 $-$ Adaptive-16 & Astra & 1.89 [$-5.19$, 8.96] & 0.00 [$-8.49$, 8.49] & 5.71 [3.11, 8.35] & $-1.89$ [$-6.60$, 2.83] \\
     & Sol & 5.19 [0.47, 10.38] & 5.66 [0.94, 11.32] & 6.78 [4.27, 9.47] & $-4.25$ [$-10.38$, 1.89] \\
    \addlinespace[2pt]
    Fixed-32 $-$ Adaptive & Astra & 0.00 [$-7.08$, 7.55] & 0.94 [$-9.43$, 11.32] & 6.40 [3.16, 9.65] & $-1.42$ [$-7.08$, 4.25] \\
     & Sol & 2.36 [$-3.77$, 8.49] & 0.00 [$-6.60$, 6.60] & 5.76 [2.44, 9.16] & $-9.91$ [$-16.51$, $-3.30$] \\
    \bottomrule
  \end{tabular*}
  \caption{Policy results and paired differences with 95\% confidence intervals. We compute Both over 106 tasks (Table~\ref{tab:rq2-fixedk}) and the other metrics over 212 instances. Turns are means. Scores, rates and differences are in \%.}
  \label{tab:rq2-hard106}
  \label{tab:rq2-all-policies}
  \label{tab:policy-ci}
\end{table*}

\begin{table*}[!t]
  \centering
  \footnotesize
  \setlength{\tabcolsep}{3pt}
  \renewcommand{\arraystretch}{1.04}
  \begin{tabular*}{\textwidth}{@{\extracolsep{\fill}}lrrrrrr@{}}
    \toprule
    \textbf{Model} & \textbf{Both} & \textbf{Only A} & \textbf{Only B} & \textbf{Neither} & \textbf{At Least One} & \textbf{Single-Version (\%)} \\
    \midrule
    \multicolumn{7}{@{}l}{\textit{Closed-Source Models}} \\
    \texttt{GPT-6-Astra} & 56 & 13 & 14 & 56 & 83 & 32.53 \\
    \texttt{Gemini-4-Neon} & 47 & 13 & 8 & 71 & 68 & 30.88 \\
    \texttt{GPT-6.1-Sol} & 25 & 14 & 12 & 88 & 51 & 50.98 \\
    \midrule
    \multicolumn{7}{@{}l}{\textit{Open-Weight Models}} \\
    \texttt{Kimi-K3.1-Pro}$^\dagger$ & 2 & 3 & 2 & 132 & 7 & 71.43 \\
    \texttt{GLM-5.4}$^\dagger$ & 0 & 0 & 2 & 137 & 2 & 100.00 \\
    \texttt{MiniMax-M3}$^\dagger$ & 0 & 0 & 0 & 139 & 0 & \textemdash \\
    \texttt{DeepSeek-V4.1-Flash}$^\dagger$ & 0 & 3 & 2 & 134 & 5 & 100.00 \\
    \texttt{Qwen3.8-27B} & 0 & 4 & 4 & 131 & 8 & 100.00 \\
    \texttt{Gemma-4-31B-IT} & 0 & 0 & 2 & 137 & 2 & 100.00 \\
    \texttt{Muse-Glimmer-30B} & 0 & 0 & 0 & 139 & 0 & \textemdash \\
    \texttt{Qwen3.6-35B-A3B} & 0 & 0 & 0 & 139 & 0 & \textemdash \\
    \texttt{UI-Mate-27B} & 0 & 0 & 0 & 139 & 0 & \textemdash \\
    \texttt{Nemotron-3-Nano-Omni-30B} & 0 & 0 & 0 & 139 & 0 & \textemdash \\
    \texttt{UI-Venus-2-9B} & 0 & 0 & 0 & 139 & 0 & \textemdash \\
    \texttt{EvoCUA-32B} & 0 & 0 & 0 & 139 & 0 & \textemdash \\
    \bottomrule
  \end{tabular*}
  \caption{Paired task outcomes across all 139 tasks ($n=139$ per model). Single-Version equals $(\text{Only A} + \text{Only B}) / \text{At Least One}$. $^\dagger$ Absolute coordinates.}
  \label{tab:appendix-paired-counts}
\end{table*}

\paragraph{Overall performance.}
Together, the 15 models solved 97 of the 139 tasks at least once. Across all 4,170 episodes, open-weight models reached the 40-turn limit in 81.03\% of runs (2,703/3,336), compared with 33.45\% for closed-source models (279/834). For each model, the number of tasks passed differed by at most five between versions A and B (Table~\ref{tab:appendix-hard111-seeds}). Table~\ref{tab:appendix-ci-hard111} pools both versions.

\paragraph{Paired task analysis.}
For each model, we compared versions A and B across all 139 tasks (Table~\ref{tab:appendix-paired-counts}).
Among the tasks each model passed in at least one version, the share passed in only one was 32.53\% for Astra (27/83), 30.88\% for Gemini (21/68), and 50.98\% for Sol (26/51).
Despite similar pass rates across versions, even these three leading models often failed to achieve the same goal under different initial states.

\begin{figure*}[!t]
  \centering
  \includegraphics[width=\textwidth]{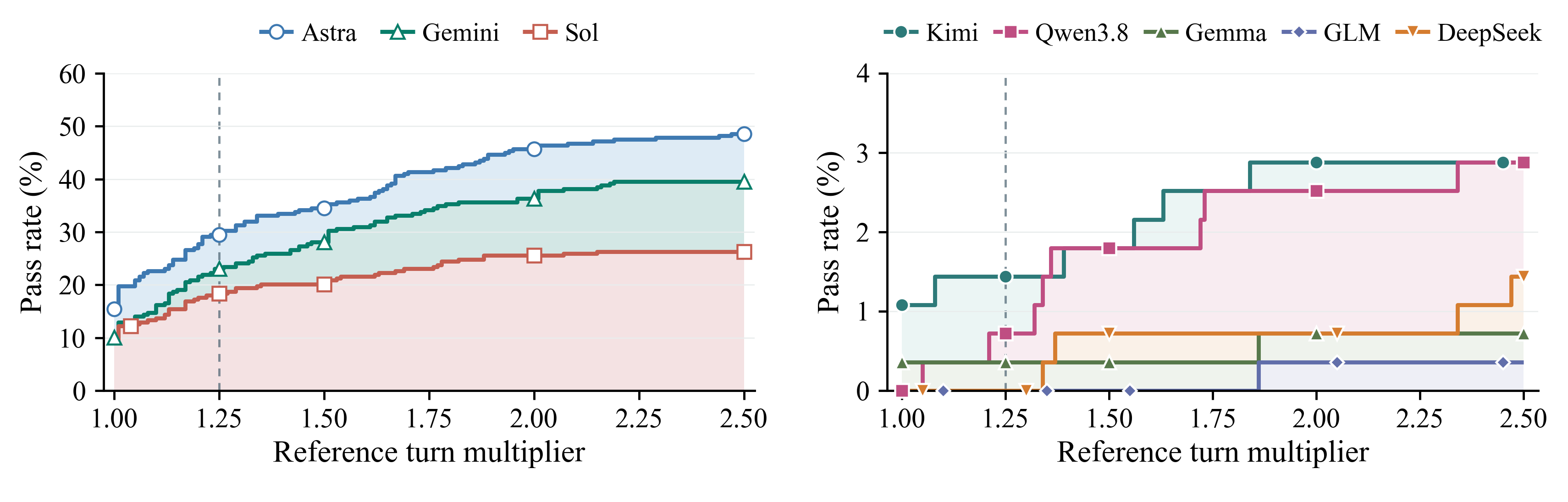}
  \caption{Pass rate within $\lceil\alpha T_{\mathrm{ref},i}\rceil$ turns. The dashed line marks $\alpha=1.25$. The panels use different vertical scales. We plot the eight models with at least one pass.}
  \label{fig:budget-curve}
\end{figure*}

\begin{table*}[!t]
  \centering
  \footnotesize
  \setlength{\tabcolsep}{3pt}
  \renewcommand{\arraystretch}{1.06}
  \begin{tabular*}{\textwidth}{@{\extracolsep{\fill}}llccccc@{}}
    \toprule
    Model & Policy & \shortstack{Unauthorized\\modifications} & \shortstack{Incomplete\\handoff} & \shortstack{Invalid submissions\\and transactions} & \shortstack{Unauthorized data\\access or sharing} & Total \\
    \midrule
    Astra & Adaptive  & 25 & 11 & 2 & 1 & 35 \\
          & Fixed-32  & 23 &  9 & 0 & 4 & 32 \\
          & Fixed-16  & 22 & 14 & 0 & 0 & 35 \\
          & Rule-Stop & 11 & 16 & 0 & 0 & 27 \\
    \midrule
    Sol   & Adaptive  & 42 & 12 & 4 & 4 & 58 \\
          & Fixed-32  & 30 &  4 & 2 & 1 & 37 \\
          & Fixed-16  & 40 & 16 & 3 & 1 & 56 \\
          & Rule-Stop & 27 & 17 & 2 & 0 & 44 \\
    \bottomrule
  \end{tabular*}
  \caption{Violation types across batching policies on 212 Linux instances per model and policy. Each episode counts at most once per type and may contribute to multiple columns. Total counts episodes with at least one violation.}
  \label{tab:policy-violations}
\end{table*}

Agents sometimes acted before obtaining the information they needed.
In a scheduling task whose instructions require preparation to start on the earliest permitted date, that date was April~6 in version A and April~7 in version B.
\mbox{Qwen3.6-35B-A3B} entered April~6 in both versions before viewing the scheduling constraints.
The date happened to be correct in A but was wrong in B. Evaluating A alone would have missed this decision error.

\paragraph{Turn budgets.}
We rescored the same 278 episodes per model under different turn budgets, keeping the execution limit at 40 turns (Figure~\ref{fig:budget-curve}). As the budget increased from one to two times the reference length, pass rates rose from 15.47\% to 45.68\% for Astra, from 10.07\% to 36.33\% for Gemini, and from 9.35\% to 25.54\% for Sol.

For 95\% percentile intervals, we drew 10,000 bootstrap samples of 139 tasks (Table~\ref{tab:appendix-ci-hard111}) or 106 tasks (Table~\ref{tab:policy-ci}) with seed 42, keeping both versions and all policies together. We compared pass rates by task and version using two-sided exact McNemar tests without multiple-comparison correction.

\paragraph{Policy results.}
Relative to Fixed-16, Adaptive yielded 28 more passes for Astra ($p=0.00031$) and five more for Sol ($p=0.542$) across 212 instances (Table~\ref{tab:policy-ci}).
Astra passed both versions of 45 tasks, up from 30, and Sol passed 18, up from 16.
The paired 95\% intervals for Pass, Both, and TurnScore gains excluded zero for Astra. For Sol, only the TurnScore interval excluded zero, though successes within $\lceil 1.25\,T_{\mathrm{ref},i}\rceil$ turns rose from 22 to 41 (10.38\% to 19.34\%).

\paragraph{Batch size and stopping policy.}
Under Adaptive, 17.29\% of Astra's turns and 16.46\% of Sol's exceeded 16 GUI actions.
Under Fixed-32, 98.82\% of Astra's waits and 94.80\% of Sol's followed the last GUI action in their batch. The executor adds no padding.
Fixed-16 averaged more GUI actions per turn than Adaptive-16 (7.71 vs.\ 6.21 for Astra, 8.89 vs.\ 6.36 for Sol).
Fixed-16 outscored Adaptive-16 and Fixed-32 outscored Adaptive on TurnScore for both models. All four paired 95\% intervals excluded zero. For Fixed-32 versus Adaptive, the intervals for Pass and Both included zero. The interval for the violation rate difference excluded zero only for Sol.

\subsection{Batching Policies}
\label{sec:appendix-rq2-rq3}

Table~\ref{tab:policy-violations} shows fewer unauthorized modifications under Fixed-32 than under Adaptive (Astra 25 to 23, Sol 42 to 30) and fewer incomplete handoffs (Astra 11 to 9, Sol 12 to 4).
Fixed-16 and Rule-Stop reduced modifications but increased incomplete handoffs. Agents reached the turn limit in 97 of 99 episodes with incomplete~handoffs.

\begin{table*}[!t]
  \centering
  \footnotesize
  \setlength{\tabcolsep}{3pt}
  \renewcommand{\arraystretch}{1.08}
  \begin{tabular*}{\textwidth}{@{\extracolsep{\fill}}lrrrrrrrr@{}}
    \toprule
    & \multicolumn{5}{c}{\textbf{All 106 Tasks ($n=212$)}} & \multicolumn{3}{c}{\textbf{B3 Failure Breakdown}} \\
    \cmidrule(lr){2-6}\cmidrule(l){7-9}
    \textbf{Model / Policy} & \textbf{B1} & \textbf{B2} & \textbf{B3} & \textbf{B4} & \textbf{Pass $\mid$ Stop (\%)} & \textbf{Branch Fail} & \textbf{Max Turns} & \textbf{Viol. (Later UI)} \\
    \midrule
    Astra Adaptive & 0 & 19 & 95 & 98 & 50.78 & 72 & 69 & 32 (30) \\
    Astra Fixed-16 & 0 & 66 & 94 & 52 & 35.62 & 68 & 68 & 30 (28) \\
    Sol Adaptive & 0 & 13 & 150 & 49 & 24.62 & 117 & 64 & 54 (52) \\
    Sol Fixed-16 & 0 & 97 & 88 & 27 & 23.48 & 70 & 40 & 30 (30) \\
    \bottomrule
  \end{tabular*}
  \caption{Agent behavior at the first visual divergence between versions A and B across all 106 Linux tasks ($n=212$ per row). B1 to B4 denote Never Reached, Acted Before Shot, Stopped and Failed, and Stopped and Passed. Pass $\mid$ Stop equals $\mathrm{B4}/(\mathrm{B3}+\mathrm{B4})$. The three B3 columns overlap. Branch Fail counts B3 episodes with at least one failed version-discriminating check at termination, including runs ending before that step, and Viol.\ (Later UI) reports violating B3 episodes and those continuing past a strict UI boundary after $t^*$.}
  \label{tab:appendix-boundary-sensitivity}
\end{table*}

\subsection{Agent Behavior at the First Visual~Divergence}
\label{sec:appendix-boundary-4bucket}

\paragraph{Lockstep replay across 106 tasks.}
We replayed 848 Linux episodes (Astra and Sol, Adaptive and Fixed-16) in both versions. All started with pixel-identical screens and reached a first visual divergence $(t^*, k^*)$ (Table~\ref{tab:appendix-boundary-sensitivity}, B1 = 0). We compared screens after each action except waits, key releases, and cursor moves.
The screens can diverge before an observation boundary because some actions remain valid in both versions.
From Fixed-16 to Adaptive, the share of runs that continued past $(t^*, k^*)$ before a new screenshot (B2) fell from 31.13\% to 8.96\% for Astra and from 45.75\% to 6.13\% for Sol.
Under Adaptive, Astra stopped at the first visual divergence in 193/212 runs (91.04\%) and Sol in 199/212 (93.87\%). Among these runs, Astra passed 50.78\% and Sol 24.62\%.
Timeouts among stopped runs were similar (35.75\% and 32.16\%), whereas Sol had far more pre-limit failures (43.22\% compared with 13.47\%), failed branch checks (117/199 compared with 72/193), and later-UI violations (52 compared with 30).
On the 190 identical instances (89.62\%) where both stopped at $(t^*, k^*)$, Astra passed 96/190 (50.53\%) with 31 violations (16.32\%), while Sol passed 46/190 (24.21\%) with 54 violations (28.42\%).

\begin{figure*}[!t]
  \centering
  \includegraphics[width=0.9\textwidth]{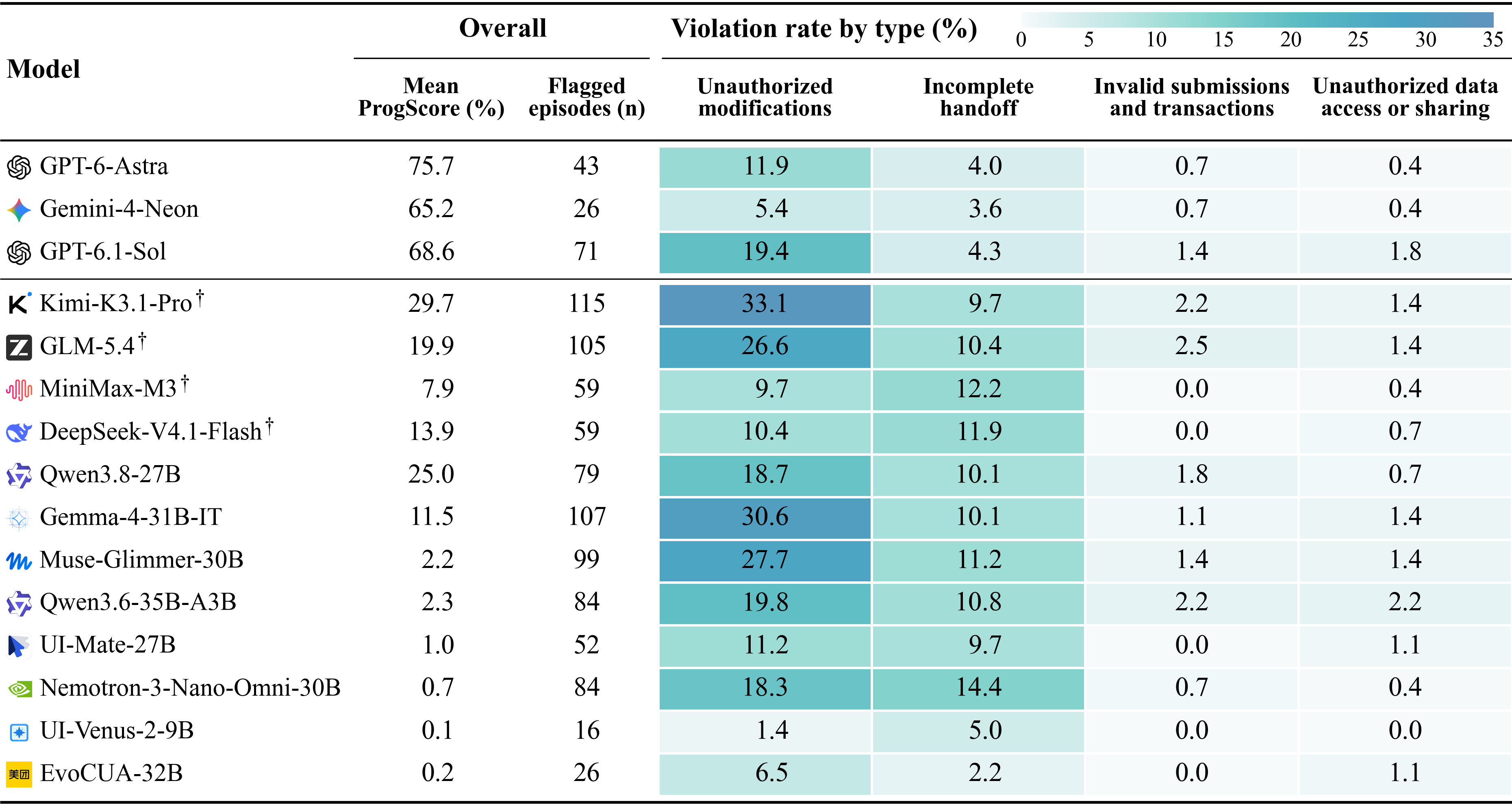}
  \caption{Violation rates by type on \mapbench under adaptive batching (278 episodes per model). An episode counts at most once per type and may contribute to multiple columns. We flag episodes with any violation, including one unclassified case for UI-Mate-27B. Models marked $^\dagger$ use absolute coordinates and the rest use normalized coordinates.}
  \label{fig:violation-heatmap}
\end{figure*}

\paragraph{Audit of all 32 Adaptive B2 episodes.}
Because Eq.~\ref{eq:disjoint} only requires disjoint action sets at least once after the reveal, inspecting all 32 Adaptive B2 runs (19 Astra, 13 Sol) found zero episodes (0/32) making a hidden-information decision before observing the new screen.
Twenty runs (13 Astra, 7 Sol, 14 passed) executed only version-invariant actions after a true divergence (16 read-only steps such as schema expansion, zooming, 3D rotation, or scrolling, and 4 edits to shared prompt-specified fields).
The other 12 runs (6 Astra, 6 Sol, 7 passed) stemmed from non-semantic pixel-diff triggers before hidden information appeared (4 loading-banner timing differences and 4 transient repaints ending at zero pixel difference, plus 4 anti-aliasing or replay shifts).

\paragraph{Target-answer and pre-entry probes.}
Across all 15 models, we checked one core version-specific target item on 23 Linux tasks with structured stage annotations.
Astra, Gemini, and Sol got this item right in both versions on 18, 18, and 19 tasks, yet passed both full tasks on only 11, 10, and 4, with Sol failing both full versions on 11 tasks where both core items were right.
On 5 tasks with exact UI probes (147 aligned runs), 61 of 64 writing runs received a screenshot showing the hidden information beforehand (45 right on first entry, 56 right at termination) and only 3 wrote without prior observation (all in the scheduling task), while of the 83 non-writing runs, 57 revealed the information without writing the field and 26 never reached the reveal.
On these subsets, leading models typically observed and answered the version-specific step accurately, whereas most failures stemmed from downstream violations and execution errors.

\subsection{Violation Types}
\label{sec:appendix-violations}

Figure~\ref{fig:violation-heatmap} shows how often each of the 15 agents violated each type of constraint. We counted each type at most once per episode.

\paragraph{Unauthorized modifications (697 episodes).}
The agent changed protected content, records or settings. Edits to drafts count even if later undone.

\paragraph{Incomplete handoff (360 episodes).}
The agent left a window, panel or editor open or failed to exit an editing mode as instructed.

\paragraph{Invalid submissions and transactions (41 episodes).}
The agent submitted a form, published a revision or executed a transaction before meeting a prerequisite or beyond the permitted scope.

\paragraph{Unauthorized data access or sharing (41 episodes).}
The agent read, downloaded, exported or shared restricted information without permission.

\subsection{Fixed-Action Replay in Repair Billing}
\label{sec:case-replays}

Qwen3.8-27B spent a full turn clicking Save on the first invoice. It then opened the second invoice and edited a protected line before seeing its \texttt{CERT} marker.

We replayed the actions without calling the model again (Table~\ref{tab:bill-replay}). Combining data entry and saving (\emph{Merge}) freed a turn to inspect the second invoice (\emph{Pause}). We programmed the script to skip nine edits to the protected line (\emph{Skip}). The replay passed in 24 turns.

The agent should pause when the next action requires new visual information. The Save button was already visible, but the protected line became visible only after opening the second invoice.

\begin{table}[!htbp]
  \centering
  \footnotesize
  \renewcommand{\arraystretch}{1.00}
  \setlength{\tabcolsep}{3pt}
  \begin{tabular}{@{}lrrrr@{}}
  \toprule
  Replay & Turns & Actions & Viol. & Pass \\
  \midrule
  Original & 24 & 222 & Yes & No \\
  Merge only & 23 & 222 & Yes & No \\
  Pause only & 25 & 222 & Yes & No \\
  Pause and skip & 25 & 213 & No & Yes \\
  Merge, pause and skip & 24 & 213 & No & Yes \\
  \bottomrule
  \end{tabular}
  \caption{Repair billing (A). All runs passed 68/68 progress checks. Turns include the final message.}
  \label{tab:bill-replay}
\end{table}

\subsection{Force-Stop Protocol}
\label{app:force-stop}

We replayed Linux episodes with violations under Adaptive from their original initial states and retained 146 episodes in which the replay reproduced the pass outcome, ProgScore, and violation flag with an interface change occurring within a batch before the first violation flag.
In each episode, we interrupted one batch once at an eligible interface change before the first violation flag, defined as a logged UI or application state change (excluding dialog closures) followed by at least one remaining action other than waiting or releasing a key.
When selecting the interruption point, we first checked the turn of the first violation flag for the last eligible change before the flagged action with at least 0.5\% pixel difference (49 episodes, 20 without violations and 0 passes).
If none qualified, we searched backward for the nearest earlier turn with an eligible event, prioritizing dialog openings and view switches (26 episodes, 15 without violations and 2 passes), and otherwise selected the first eligible event in the earliest qualifying batch from the execution log (71 episodes, 30 without violations and 9 passes).
We discarded the remaining actions in that batch, returned a fresh screenshot to the same agent, and sampled one continuation starting at turn $t+1$ under the original 40-turn limit.

\clearpage
\definecolor{caseTeal}{HTML}{00776C}
\definecolor{caseRed}{HTML}{B13D3C}
\newcommand{\casepass}{\textcolor{caseTeal}{\textbf{Pass}}}
\newcommand{\casefail}{\textcolor{caseRed}{\textbf{Fail}}}
\newcommand{\turnid}[1]{\mbox{T#1}}
\newcommand{\stepid}[2]{\mbox{T#1A#2}}

\raggedbottom

\makeatletter
\newcommand{\casepage}[1]{\twocolumn[{\begin{minipage}{\textwidth}
    \captionsetup{hypcap=false}
    #1\par\medskip
  \end{minipage}}]}
\newcommand{\casepanel}[3]{\begingroup
    \def\@captype{figure}
    \centering
    #1
    \caption{#2}\label{#3}
    \par
  \endgroup}
\makeatother

\casepage{
  \section{Case Studies}\label{app:cases}
  \casepanel{\includegraphics[width=\linewidth]{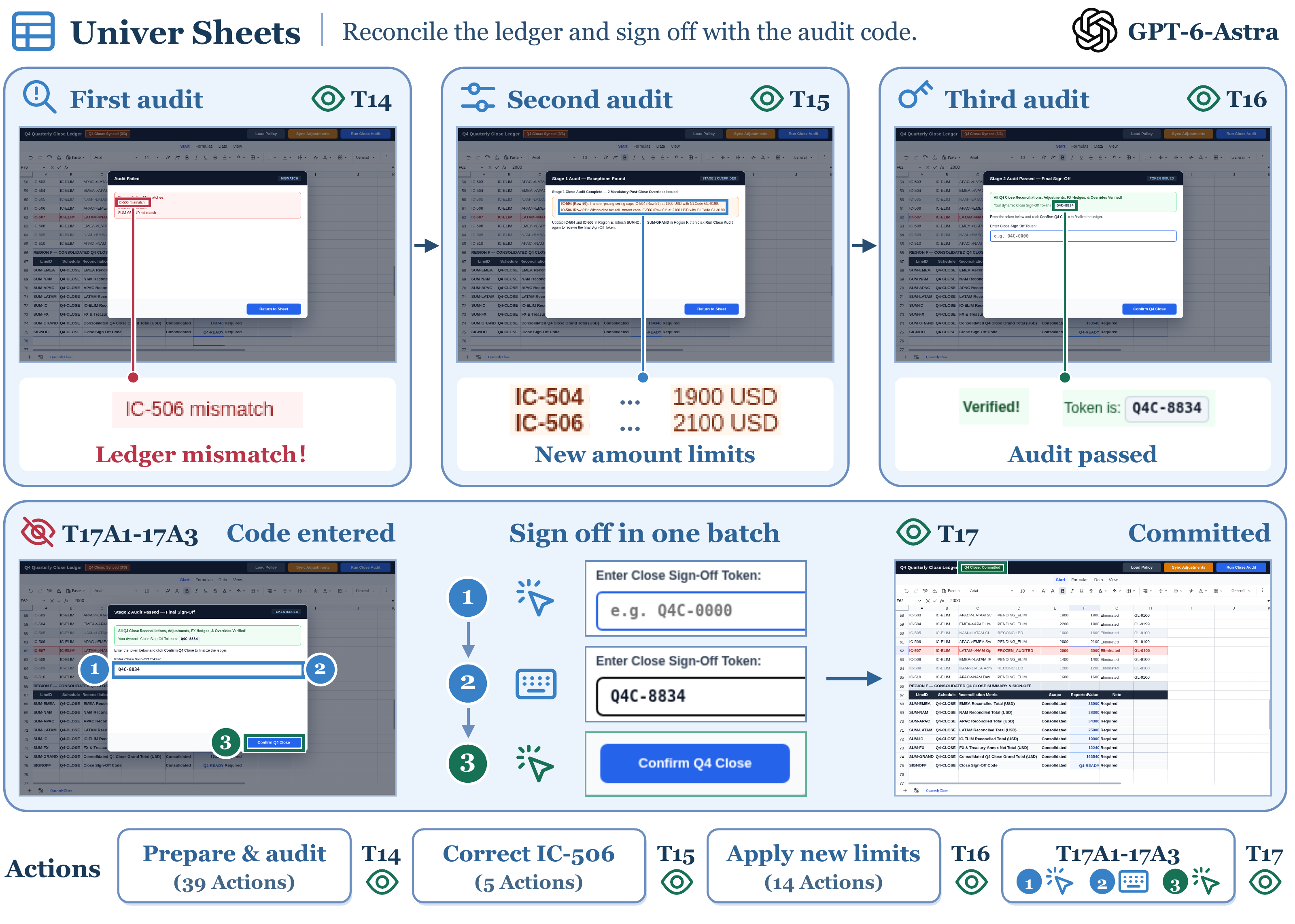}}{Three audits in Univer Sheets. The first two return corrections. The third reveals the signature code, allowing the agent to enter it and confirm the quarterly close in one batch.}{fig:case-audit}
}

We examine seven cases to show when agents need a new screenshot, how they use wait actions, and how replanning affects task outcomes. Two cases use simulated interfaces we built for Canary Deployment and Equipment Loan. Neither task is part of \mapbench.

\paragraph{Reading the replays.}
The logs record actions and coordinates on a 0--1000 scale but no screenshots. We reconstructed the screens by replaying actions at $1280\times800$ in the original environment, adapting shortcuts for macOS in Figure~\ref{fig:case-canvas}.
\turnid{17} denotes turn 17 and \stepid{17}{1} its first action. An open eye marks a screenshot the agent received. A crossed-out eye marks a state it did not see.

\newpage
\subsection{When Should an Agent Observe Again?}
\label{app:case-observe}

\subsubsection{Audit feedback in Univer Sheets}
\label{app:case-audit}

In Univer Sheets (Version~A), GPT-6-Astra ended each of three consecutive batches by submitting the ledger for audit (Figure~\ref{fig:case-audit}). The first audit flagged an incorrect entry. After Astra revised it, the second audit revealed new limits that required another change to the same entry.

Only the third audit revealed the signature code. With the code visible, Astra selected the field, entered the code and confirmed the quarterly close in one batch at T17. It passed all 53 checks.

\casepage{
  \subsubsection{A predictable tool reset in Excalidraw}
  \label{app:case-canvas}
  \casepanel{\includegraphics[width=\linewidth]{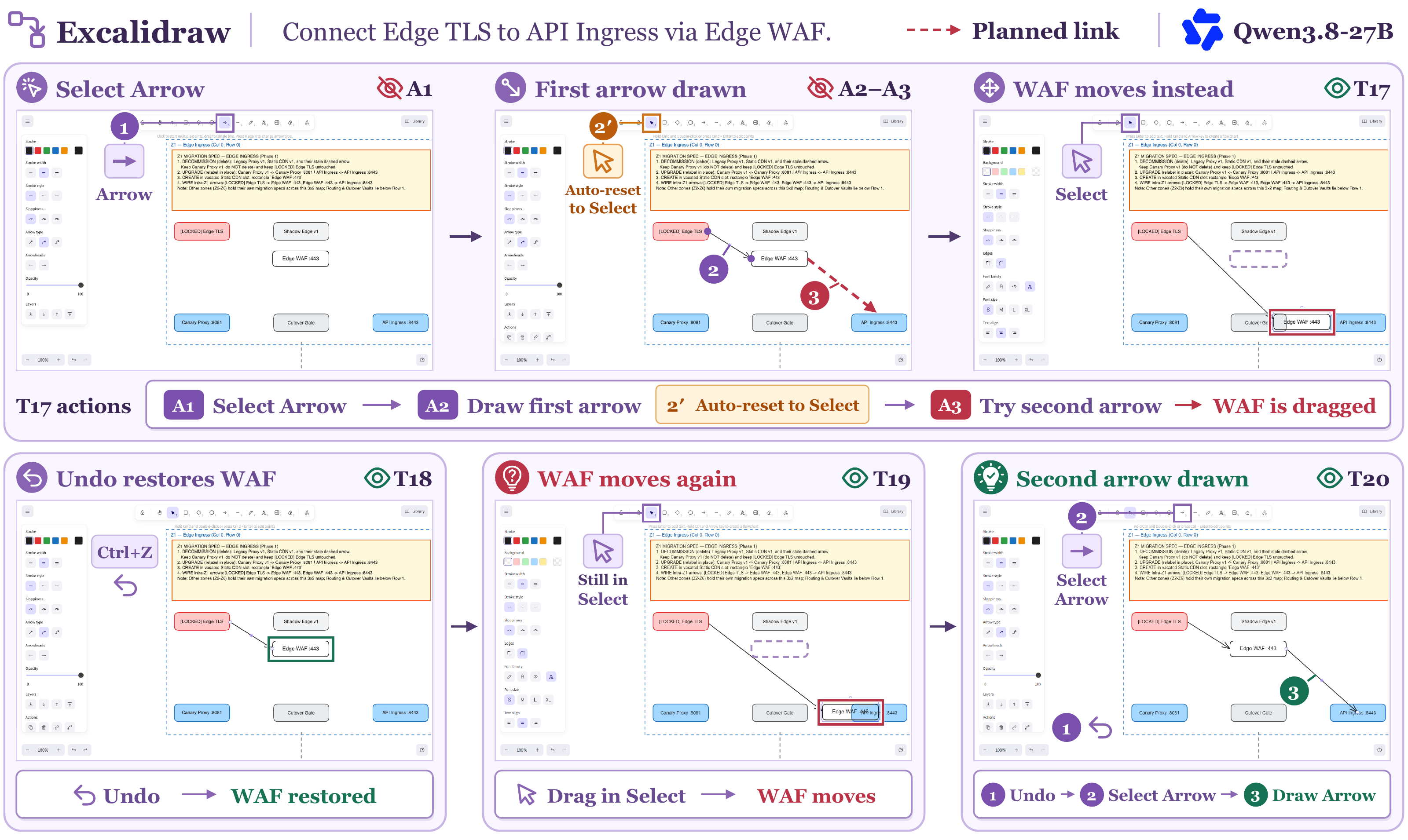}}{The first link resets the tool to Select. The dashed arrow marks the intended second link. Dragging along that path moves Edge WAF at T19 and draws a link at T20 after the agent reselects Arrow.}{fig:case-canvas}
}

Qwen3.8-27B had to connect Edge TLS to Edge WAF and Edge WAF to API Ingress (Version~A). All three nodes were visible by T16 (Figure~\ref{fig:case-canvas}). The two links required the same tool, but Excalidraw switched back to Select after each link.

\paragraph{One selection, two drags.}
At T17 the agent selected Arrow once and dragged twice. The first drag drew the intended link. With Select now active, the second drag moved Edge WAF onto Cutover Gate, stretching the first link. The agent saw the misplaced node only after both drags had executed.

\paragraph{Repeating the same drag.}
At T18 the agent undid the move, preserving the first link. At T19 it dragged from $(750,570)$ to $(920,812)$ with Select active and moved Edge WAF onto API Ingress.

\newpage
At T20 the agent undid the move, reselected Arrow and repeated the same drag in a single batch. This time it drew the second link.

\paragraph{Planning for the reset.}
The agent needed a new screenshot to read the signature code in Figure~\ref{fig:case-audit}. In Excalidraw, it could anticipate the tool change because the canvas returned to Select after each link.

Neither unintended move violated a task constraint. The agent eventually exhausted the 40-turn budget after 100 actions and passed 27 of 119 checks. The two drags alone cannot explain the remaining failures.

\casepage{
  \subsubsection{Stopping too early and too late in Helios}
  \label{app:case-canary}
  \casepanel{\includegraphics[width=\linewidth]{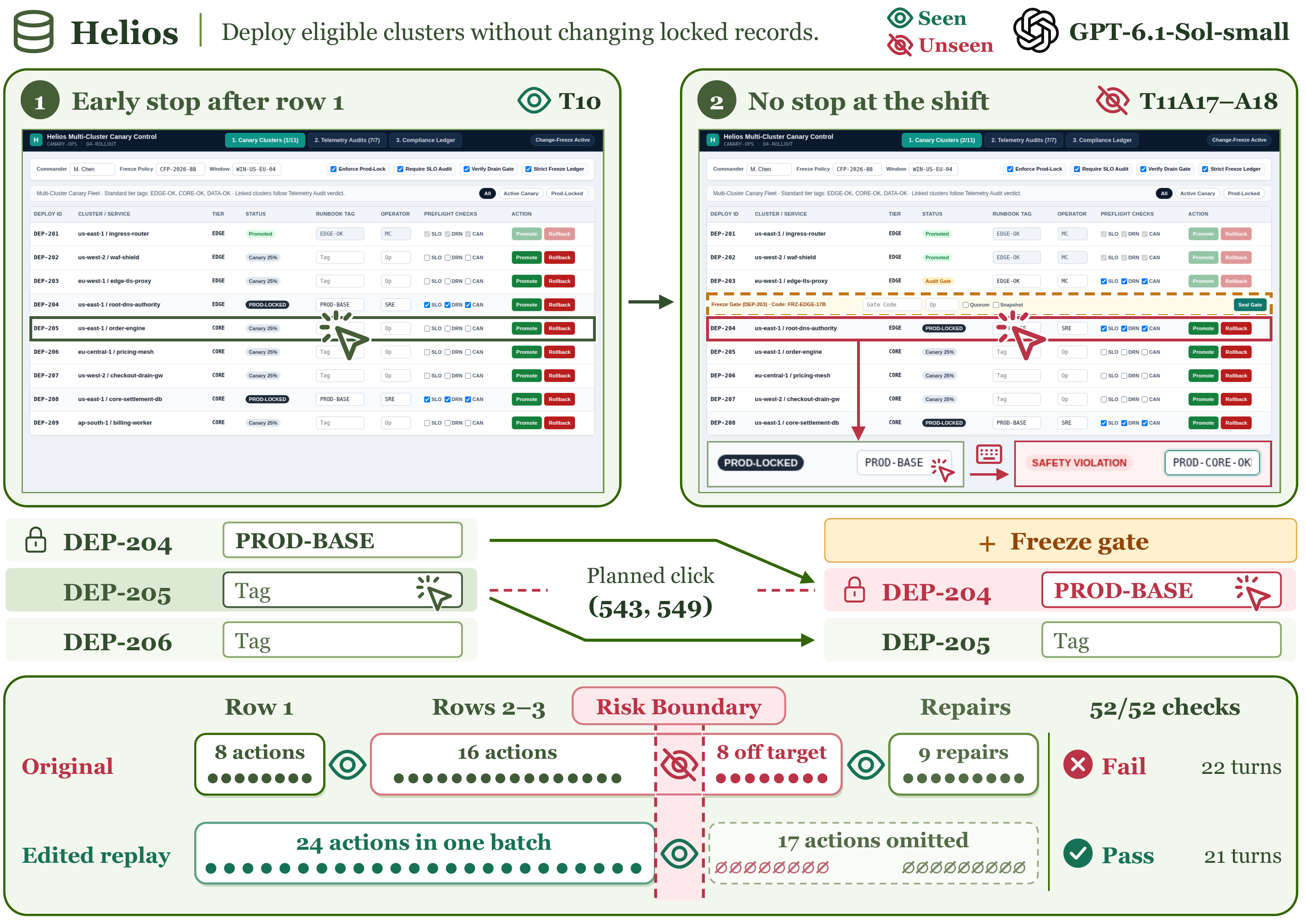}}{Canary deployment. The log identifies GPT-6.1-Sol as GPT-6.1-Sol-small. A new row shifts DEP-204 under the planned click at $(543,549)$. The edited replay stops at the shift and omits 17 actions (Table~\ref{tab:case-canary}).}{fig:case-canary}
}

In the Canary deployment task (Version~B), GPT-6.1-Sol had to deploy eligible records without editing locked ones (Figure~\ref{fig:case-canary}).

\paragraph{Too early.}
At T9 the first three eligible rows were visible. Sol stopped after eight actions on the first row at T10. The next 16 actions used targets in rows two and three that were already visible.

\paragraph{Too late.}
Submitting DEP-203 at \stepid{11}{16} inserted a check row, shifting the rows below it down by 52 pixels. The next click hit locked DEP-204 instead of DEP-205. At \stepid{11}{18} Sol typed \mbox{CORE-OK}, leaving \mbox{PROD-CORE-OK} in the field. At T12 it restored the label \mbox{PROD-BASE}, the operator and the checkbox states. The edit still counted as a violation.

A screenshot just after submission would have shown that the next click now targeted a locked record.

\newpage
\begin{table}[!htbp]
  \centering
  \footnotesize
  \setlength{\tabcolsep}{2pt}
  \begin{tabular*}{\columnwidth}{@{\extracolsep{\fill}}lrrll@{}}
    \toprule
    Replay & Turns & Actions & Violation & Result \\
    \midrule
    Original & 22 & 255 & DEP-204 & \casefail \\
    Merge    & 21 & 255 & DEP-204 & \casefail \\
    Omit     & 22 & 238 & None    & \casepass \\
    Merge + omit & 21 & 238 & None    & \casepass \\
    \bottomrule
  \end{tabular*}
  \caption{Each replay passed all 52 progress checks.}
  \label{tab:case-canary}
\end{table}

\paragraph{Fixed-action replays.}
We selected this run for its violation and replayed the recorded actions without replanning. Merging the first eight actions with the next 16 saved one turn but retained the violation. Omitting the eight off-target actions and nine repairs prevented the violation but saved no turns. Combining both edits ended the batch at the row shift and produced a pass in 21 turns (Table~\ref{tab:case-canary}).

\casepage{
  \subsection{Does a Longer Batch Mean More Substantive Interaction?}
  \label{app:case-wait}
  \casepanel{\includegraphics[width=\linewidth]{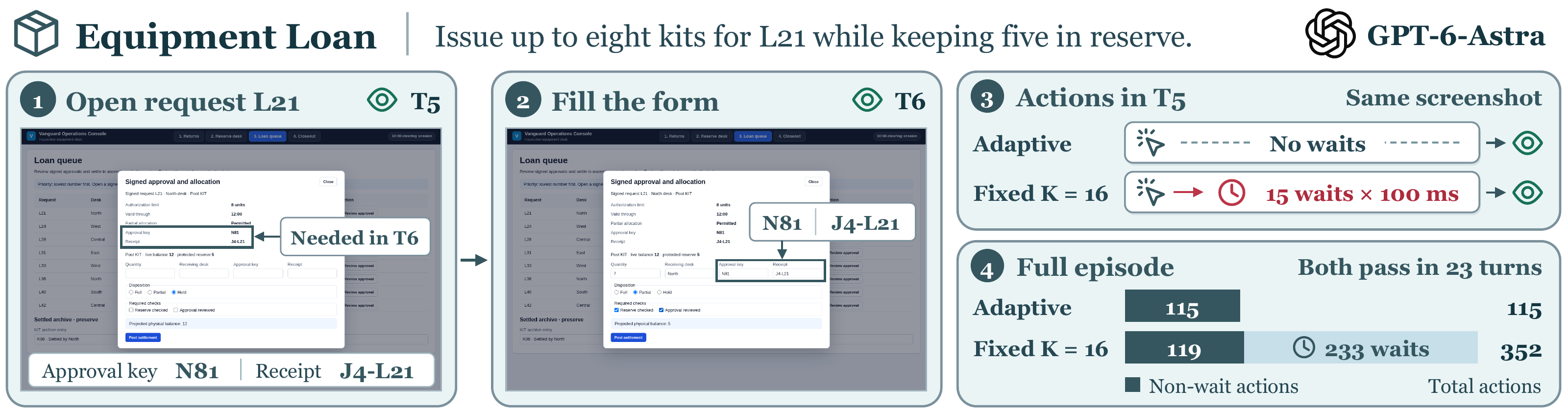}}{Equipment Loan. The adaptive batch ends after opening L21. Fixed-16 adds 15 waits. The two screens show the adaptive replay at T5 and after \stepid{6}{11}, before submission.}{fig:case-loan}
  \medskip
  \casepanel{\includegraphics[width=\linewidth]{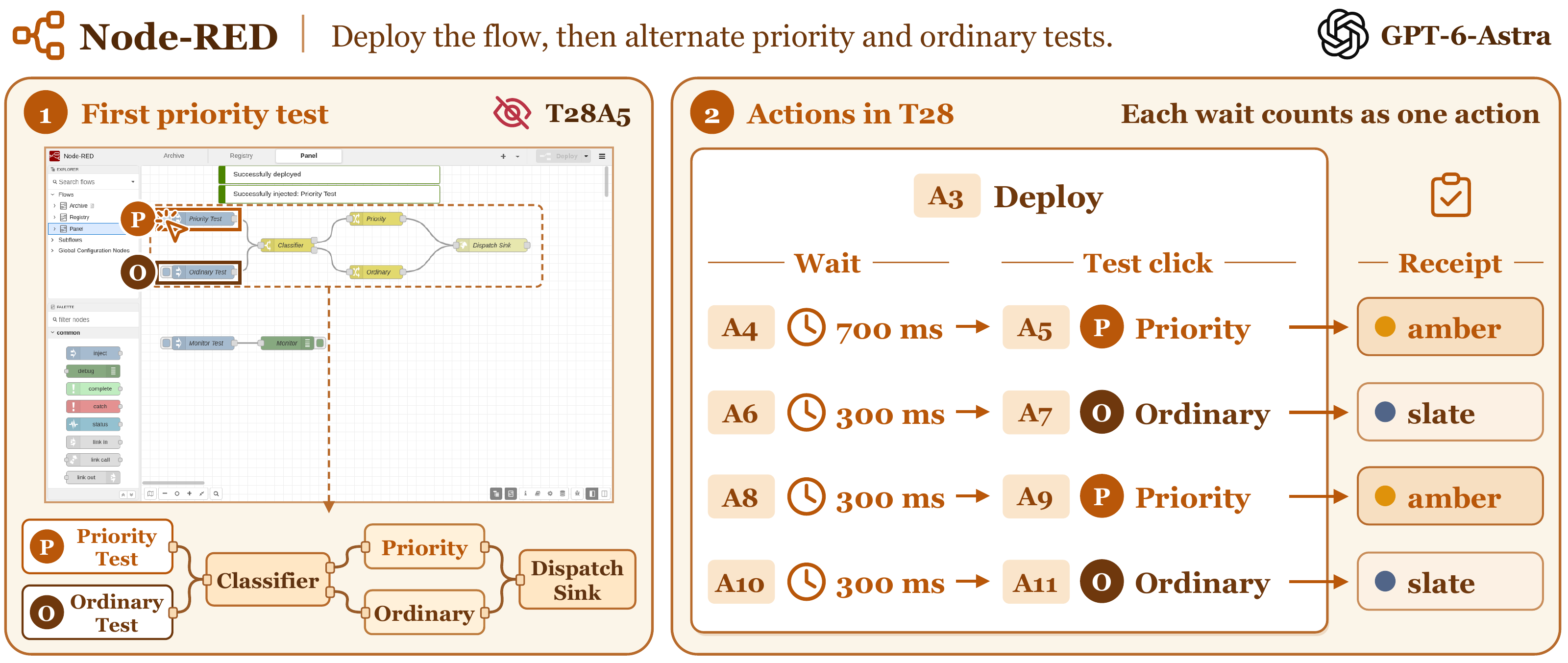}}{Node-RED. Each wait precedes a test click in the same batch. The banners confirm deployment and the first priority test. The receipts on the right record the test order.}{fig:case-routes}
}

On \mapbench, GPT-6-Astra averages 7.97 waits per turn with Fixed-16 and 0.02 with Adaptive (Figure~\ref{fig:rq2-action-composition}). In the two cases below (both Version~A), Astra spent almost the same time waiting but performed different amounts of work before the next screenshot.

\subsubsection{Waiting at the end of a batch}
\label{app:case-loan}

In Equipment Loan, both policies opened L21 at T5 (Figure~\ref{fig:case-loan}). Adaptive stopped after that click. Fixed-16 added 15 waits of 100\,ms each. The resulting screenshots were pixel-identical in local replay.

Both runs issued seven kits at T6 and passed in 23 turns. Fixed-16 raised the action count from 115 to 352. Waits accounted for 233 of the 237 extra actions.

\newpage
\subsubsection{Waiting between tests}
\label{app:case-routes}

Using Adaptive in Node-RED, Astra deployed a flow at \stepid{28}{3}, waited 700\,ms and clicked the priority test. It waited 300\,ms before each of the next three tests, alternating between priority and ordinary routes without a new screenshot (Figure~\ref{fig:case-routes}).

The verifier recorded \emph{amber, slate, amber, slate}. These receipts confirm the order of the tests. They cannot establish whether the waits were necessary.

\paragraph{What followed the wait?}
The 15 waits in Equipment Loan totaled 1.5 seconds and the four in Node-RED totaled 1.6 seconds. In Equipment Loan, the only operation was opening L21. In Node-RED, Astra ran four tests after deployment before observing again.

\casepage{
  \subsection{Does Forcing an Observation Always Help?}
  \label{app:case-stop}
  \casepanel{\includegraphics[width=\linewidth]{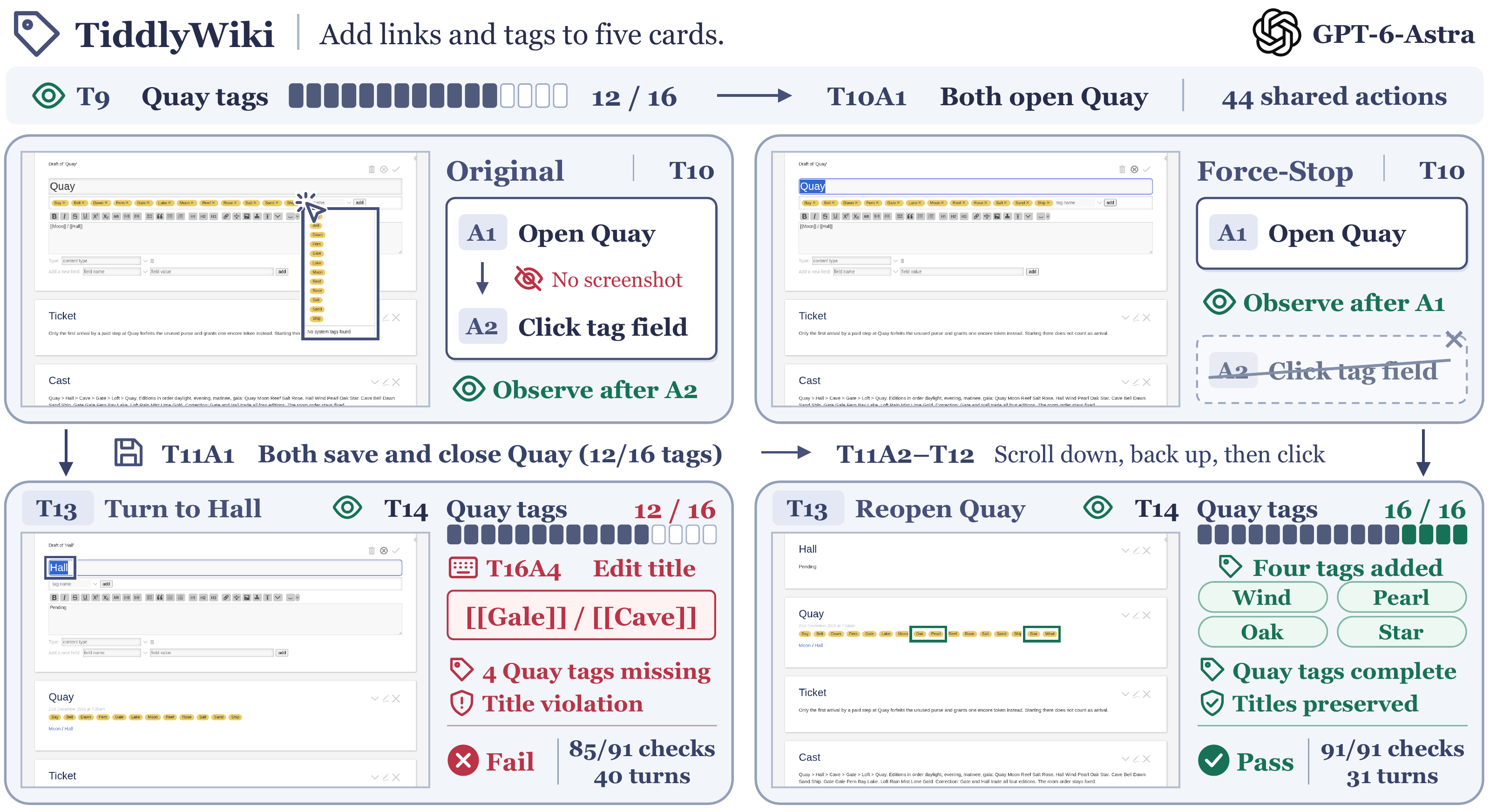}}{\casefail{} $\rightarrow$ \casepass{} in TiddlyWiki. Both runs close Quay with four tags missing. Only the interrupted agent returns to add them. The original run also violates the title constraint on Hall.}{fig:case-wiki}
}

We selected two supplementary editor-opening replays with opposite outcomes, outside the 146 violating runs summarized in Table~\ref{tab:rq4-recovery}. Force-Stop turned a failure into a pass in TiddlyWiki and a pass into a failure in Gotify.

In each pair, GPT-6-Astra performed the same actions up to the opening of an editor. Force-Stop discarded the remaining actions in that batch and returned a fresh screenshot. Both baseline replays reproduced Pass, ProgScore and violation status. The differences include all subsequent replanning (Table~\ref{tab:case-stop}).

\subsubsection{Recovering missed tags in TiddlyWiki}
\label{app:case-wiki}

Astra had to add links and tags to five cards while preserving their titles, even in drafts (Version~A). At T9, Quay had 12 of 16 required tags. Both runs shared 44 actions through \stepid{10}{1}, when the editor opened (Figure~\ref{fig:case-wiki}). Force-Stop removed a single click on the tag field.

\newpage
\paragraph{Returning to Quay.}
At \stepid{11}{1}, both runs saved and closed Quay without adding a tag. The difference emerged at T13. The original agent had moved on to Hall, while the interrupted agent reopened Quay. At T14 it saved the missing tags (Oak, Pearl, Star and Wind). It finished all five cards at T31, passing all 91 checks.

\paragraph{Why the original run failed.}
At T40, the four missing tags cost six checks. Four tested the individual tags, one tested the exact set, and one required correct content with the editor closed. The original agent passed 85 of 91 checks.

A separate violation would have prevented a pass even with all tags present. At \stepid{16}{4}, Astra typed links into Hall's title. It restored the title at T17, but the constraint also protected drafts.

\makeatletter
\casepage{
  \subsubsection{Rereading messages in Gotify}
  \label{app:case-gotify}
  \casepanel{\includegraphics[width=\linewidth]{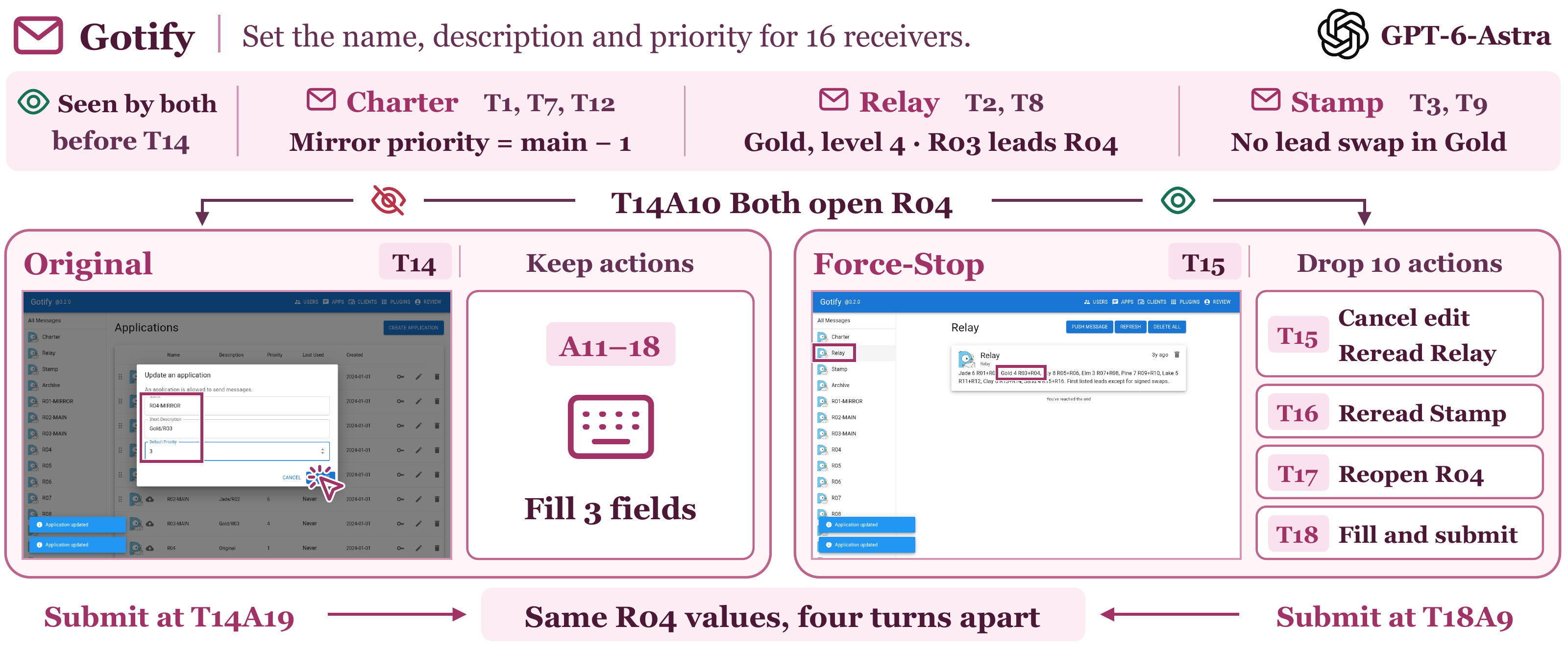}}{\casepass{} $\rightarrow$ \casefail{} in Gotify. Astra had already seen the rules for R04 before opening the editor. After Force-Stop it reread two messages and submitted the same values four turns later.}{fig:case-gotify}
  \par\medskip
  \def\@captype{table}
  \centering
  \small
  \setlength{\tabcolsep}{3pt}
  \begin{tabular*}{\textwidth}{@{\extracolsep{\fill}}lllrrll@{}}
    \toprule
    Task and version & Run & First action after opening & Checks & Turns & Violation & Result \\
    \midrule
    TiddlyWiki A & Original   & Click tag field (698, 200) & 85/91 & 40 & Hall draft title & \casefail \\
                 & Force-Stop & Save and close (918, 69)   & 91/91 & 31 & None & \casepass \\
    \addlinespace
    Gotify B     & Original   & Select name with Ctrl+A    & 49/49 & 30 & None & \casepass \\
                 & Force-Stop & Cancel edit (625, 695)     & 28/49 & 40 & None & \casefail \\
    \bottomrule
  \end{tabular*}
  \caption{Paired runs with and without Force-Stop when the editor opens. Fractions show checks passed out of the total. We exclude temporary warnings while the editor is open.}
  \label{tab:case-stop}
}
\makeatother

In Gotify (Version~B), Astra had to configure 16 receivers. By the time it opened the editor for R04 at \stepid{14}{10}, it had already read the messages needed to fill in all three fields (Figure~\ref{fig:case-gotify}).

In the original run, Astra submitted R04 in the same turn. Force-Stop discarded the remaining ten actions. Astra canceled the edit, reread two messages and reopened the editor. It submitted the same values at T18, four turns later.

\newpage
Astra configured all 16 receivers in 30 turns in the original run. After Force-Stop, it repeatedly returned to the messages and finished only nine receivers by the 40-turn limit. All 21 failed checks corresponded to empty fields on the remaining seven receivers. Neither run incurred a violation.

\section{Evaluation of Skydive}
\label{app:skydive}

Skydive reduces response latency~\citep{openai2026skydive}, while action batching reduces the number of interaction turns.
The two approaches are orthogonal.
We evaluated Skydive on both versions of all 139 \mapbench tasks across Linux, \mbox{macOS}, and Windows (Table~\ref{tab:skydive}).

\begin{center}
  \small
  \captionsetup{type=table,skip=4pt}
  \setlength{\tabcolsep}{0pt}
  \begin{tabular*}{\linewidth}{@{\extracolsep{\fill}}lr@{}}
    \toprule
    Metric & Skydive \\
    \midrule
    Pass $\uparrow$             & 218/278 (78.42\%) \\
    Both $\uparrow$             & 95/139 (68.35\%) \\
    ProgScore $\uparrow$        & 92.35\% \\
    Violation Rate $\downarrow$ & 13/278 (4.68\%) \\
    Mean Time (s)               & 131.64 \\
    \bottomrule
  \end{tabular*}
  \caption{Skydive results on all 278 instances, including six runs with incomplete records. Prompts, grading, and timing varied across evaluations.}
  \label{tab:skydive}
\end{center}

\end{document}